\documentclass[10pt,twocolumn,letterpaper]{article}
\usepackage{times}
\usepackage[T1]{fontenc}
\usepackage{amsmath,amssymb}
\usepackage{graphicx}
\usepackage{booktabs}
\usepackage{multirow}
\usepackage{tabularx}
\usepackage{xcolor}
\usepackage{colortbl}
\usepackage[format=plain,labelformat=simple,labelsep=period,font=small,compatibility=false]{caption}
\usepackage[numbers,sort&compress]{natbib}
\usepackage{enumitem}
\definecolor{pluginrow}{RGB}{214,235,249}
\definecolor{linkblue}{rgb}{0.21,0.49,0.74}
\usepackage[pagebackref,breaklinks,colorlinks,allcolors=linkblue,hypertexnames=false]{hyperref}
\usepackage[capitalize]{cleveref}
\crefname{section}{Sec.}{Secs.}
\Crefname{section}{Section}{Sections}
\crefname{table}{Tab.}{Tabs.}
\Crefname{table}{Table}{Tables}
\crefname{suppsection}{Supp.}{Supp.}
\Crefname{suppsection}{Supp.}{Supp.}

\setlist[itemize,enumerate]{noitemsep,leftmargin=*,topsep=0pt}

\ifdefined\XeTeXversion
    \catcode"2019=13
    \def’{\textquoteright}
\fi

\newcommand{\PaperTitle}{Back to Structure: Refining Object State Predictions in World Models with Latent Graph Representations}
\newcommand{\maketitlesupplementary}{%
    \twocolumn[\centering\Large\textbf{\PaperTitle}\\
        \vspace{0.5em}Supplementary Material\\
        \vspace{1em}]%
}
\title{\PaperTitle}
\author{%
    Yipeng Li\textsuperscript{1,2}\quad
    Zezhong Ding\textsuperscript{1,2}\quad
    Xike Xie\textsuperscript{1,2}\thanks{Corresponding Author.}\\
    \textsuperscript{1}\,University of Science and Technology of China (USTC)\\
    \textsuperscript{2}\,Data Darkness Lab, MIRACLE Center, Suzhou Institute for Advanced Research, USTC\\
    {\small\{liyipeng0131, zezhongding\}@mail.ustc.edu.cn, xkxie@ustc.edu.cn}
}
\date{}
\makeatletter
\renewcommand{\@seccntformat}[1]{\csname the#1\endcsname.~}
\renewcommand{\section}{\@startsection{section}{1}{0pt}%
    {-10pt plus -2pt minus -2pt}{7pt}{\normalfont\large\bfseries}}
\renewcommand{\subsection}{\@startsection{subsection}{2}{0pt}%
    {-8pt plus -2pt minus -2pt}{5pt}{\normalfont\fontsize{11}{12}\selectfont\bfseries}}
\renewcommand{\subsubsection}{\@startsection{subsubsection}{3}{0pt}%
    {-6pt plus -2pt minus -2pt}{3pt}{\normalfont\normalsize\bfseries}}
\renewenvironment{abstract}{%
    \centerline{\large\bfseries Abstract}%
    \vspace*{12pt}\noindent\itshape\ignorespaces
}{\vspace*{12pt}}
\renewcommand{\@maketitle}{%
    \newpage
    \vbox to 121pt{%
        \hsize=\textwidth
        \vss
        \begin{center}
            {\Large\bfseries\@title\par}%
            \vspace*{24pt}%
            {\normalfont\large
                \begin{tabular}[t]{@{}c@{}}\@author\end{tabular}\par}%
            \vskip 0.5em%
            \vspace*{13pt}%
        \end{center}%
    }%
}
\makeatother
\hypersetup{
    pdftitle={\PaperTitle},
    pdfauthor={Yipeng Li, Zezhong Ding, Xike Xie}
}

\begin{document}
\maketitle
\flushbottom

\begin{abstract}
World models predict scene evolution by learning how objects change and interact. Their learned perception and dynamics components provide a reusable foundation, yet the underlying object relations are often left implicit, lacking explicit structural inductive biases. This motivates a relational plug-in that brings explicit structure to predictions while reusing pretrained components. It must fit the host's existing prediction interfaces and refine states without distorting its learned representations. We therefore introduce RelWorld, a graph-structured plug-in that organizes object dependencies through latent graph representations without retraining the host. RelWorld comprises two core components for input-side and output-side adaptation. Temporal discrete interaction modeling maintains history-dependent edge modes to selectively route relational messages to the frozen predictor. Building on the resulting predictions, continuous relation-weighted state refinement learns directed cross-object influences to produce bounded state corrections within the host's learned space, retaining its original prediction as a reference. Extensive experiments across six pretrained hosts show that RelWorld's plug-in adaptation outperforms unmodified hosts and representative plug-ins in video prediction, physical scene understanding, and goal-conditioned planning, while requiring less than 5\% of the host training time for additional adaptation.
\end{abstract}

\section{Introduction}
\label{sec:introduction}

World models learn predictive representations of an environment, allowing an agent to anticipate future observations and evaluate possible actions~\cite{hafner2019learning,hafner2025mastering}. In visual scenes, these predictions depend on the motion of individual objects and on how they interact. Object-centric learning provides a structured starting point by decomposing images and videos into object-level representations, or slots~\cite{locatello2020slotattention,kipf2022conditional}. Recent world models build on these representations through temporal attention, latent-action conditioning, and object-level masked prediction, supporting video prediction, reasoning, and planning~\cite{wu2023slotformer,villar2025playslot,nam2026causaljepa}.

\begin{figure}[t]
    \centering
    \includegraphics[width=\linewidth,pagebox=cropbox]{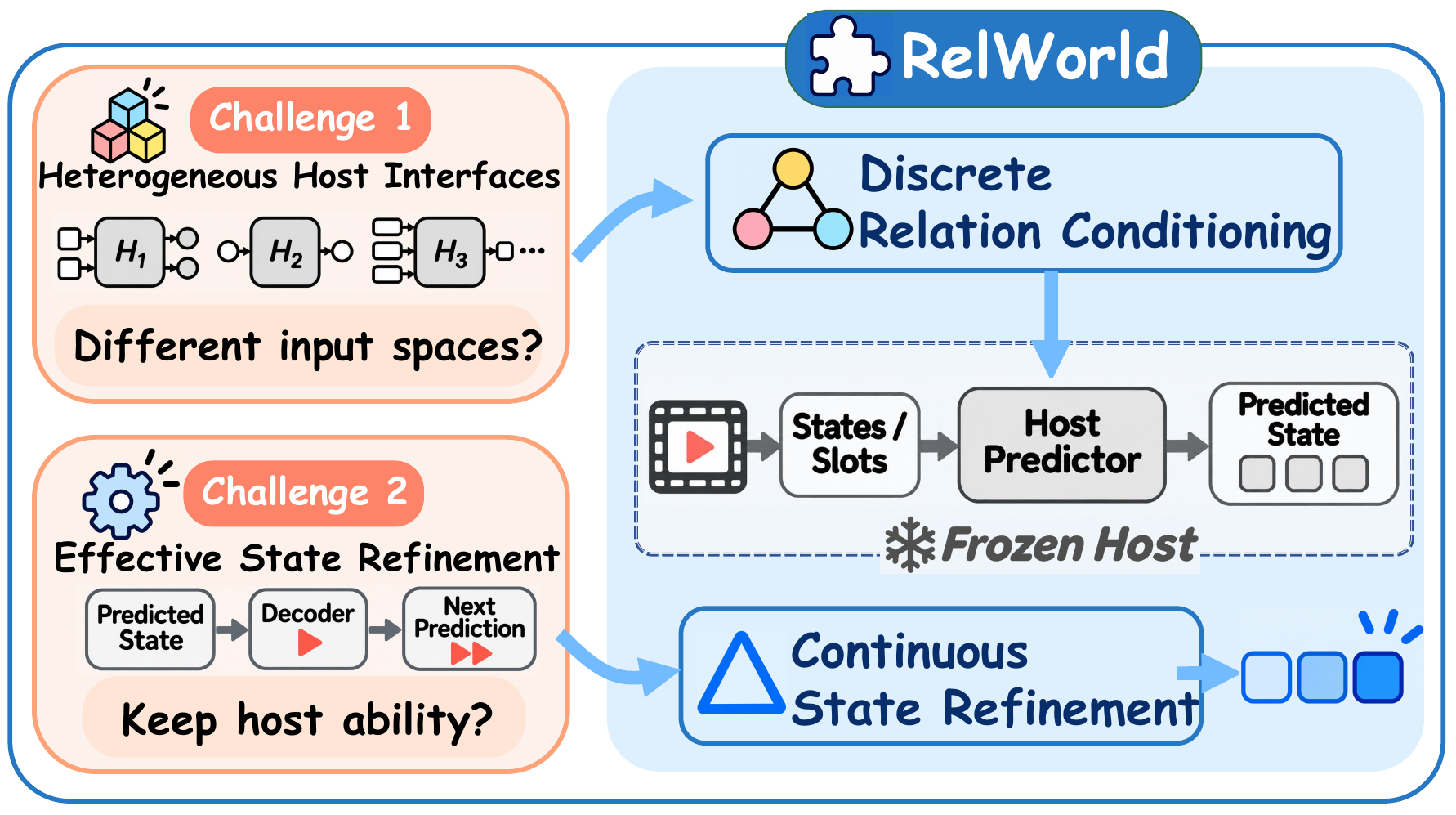}
    \caption{\textbf{Adapting pretrained world models with RelWorld.} A reusable relational plug-in must accommodate heterogeneous host interfaces and refine predicted states without disrupting the host's learned representation space. RelWorld addresses these challenges through discrete relation conditioning and continuous state refinement, while keeping the pretrained host frozen.}
    \label{fig:relworld_motivation}
    \vspace{-10pt}
\end{figure}

Once trained, these models already provide a scene encoder, temporally organized object representations, and a dynamics predictor. These components offer a reusable foundation. Instead of rebuilding the entire perception-prediction pipeline, this motivates us to augment a pretrained world model through a lightweight adapter module~\cite{houlsby2019parameter} that operates directly on its existing representations. Low-rank and prompt-based methods~\cite{hu2022lora,jia2022visual} provide compact adaptation mechanisms, but do not explicitly organize adaptation around object-to-object relations.

Graphs provide an explicit way to organize these object dependencies, as demonstrated by interaction networks~\cite{battaglia2016interaction}. Structured world models such as C-SWM~\cite{kipf2020contrastive} are trained from scratch, jointly learning object representations and graph-based dynamics. Its encoder and dynamics are co-adapted to its own latent space, so directly inserting these graph updates into a frozen host risks shifting the feature distributions expected by the host's decoder and dynamics predictor. For plug-in adaptation, relational computation must therefore improve prediction while remaining compatible with the host's established representations. We study \emph{relational adaptation} of pretrained world models and introduce \textbf{RelWorld}, a graph-structured plug-in that works through the host's existing representations and prediction interfaces. The pretrained host components remain frozen, making their effective reuse central to the two plug-in adaptation challenges illustrated in \cref{fig:relworld_motivation}.

\noindent\textbf{Challenge 1: Host-Compatible Plug-in Integration.}
Pretrained world models differ in their state representations and conditioning mechanisms. A reusable relational plug-in must introduce evolving interaction information through the host's existing prediction interfaces while retaining its pretrained perception and dynamics. Constructing relational features alone does not determine how a frozen predictor can use them. The challenge is to translate this information into suitable conditioning messages that guide prediction across different host architectures.

\noindent\textbf{Challenge 2: Effective Plug-in State Refinement.}
Beyond fitting the input interface, a relational plug-in must improve the host's predicted states. These states occupy a learned representation space used by the host's decoder and dynamics model, so corrections affect both the current output and subsequent predictions. The challenge is to exploit cross-object influences to improve recursive prediction while retaining the host prediction as a reference and keeping the refined states usable by its pretrained components.

RelWorld addresses these adaptation challenges through input-side conditioning and output-side refinement. For input-side adaptation, \emph{temporal discrete interaction modeling} maintains history-dependent modes that select relation-message types, with learned projections mapping the resulting messages to the host's existing prediction inputs. For output-side adaptation, \emph{continuous relation-weighted state refinement} learns directed influence weights and aligns predicted changes in learned feature coordinates. It combines the transported changes with predicted-state information to produce bounded residual corrections in the host's original representation space. The refined states return to the host for subsequent prediction. Together, these designs provide a common relational adaptation scheme across hosts while reusing their pretrained perception and dynamics modules.

We evaluate RelWorld as a plug-in for six pretrained hosts across video prediction, physical scene understanding, and goal-conditioned planning. Comparisons with the corresponding unmodified hosts show gains in prediction and downstream performance. Alternative plug-in baselines further assess the effectiveness of the relational adaptation design. Our contributions are threefold:
\begin{itemize}
    \item We introduce RelWorld, a graph-structured plug-in for adapting pretrained world models through their existing representations and prediction interfaces, while reusing their learned perception and dynamics.
    \item We develop history-dependent discrete relation-message routing and continuous directed change transport, providing host-compatible conditioning and bounded state refinement within the host's learned representation space.
    \item Extensive experiments demonstrate that RelWorld achieves an average relative improvement of 10.72\% over unmodified hosts and up to 56.21\% lower LPIPS on the ButtonPress~\cite{yu2020metaworld} dataset, with plug-in adaptation requiring less than 5\% of the host training time.
\end{itemize}

\section{Related Work}
\noindent\textbf{Object-Centric World Models.} Object-centric world modeling connects object discovery with dynamics prediction. Slot Attention~\cite{locatello2020slotattention}, SAVi~\cite{kipf2022conditional}, and VideoSAUR~\cite{zadaianchuk2023objectcentric} learn representations from images and videos, while STOVE~\cite{kossen2020structured} and G-SWM~\cite{lin2020improving} couple discovery with generative dynamics. With object states established, prediction requires combining temporal evolution with interactions: SlotFormer~\cite{wu2023slotformer} models them jointly, OCVP~\cite{villar2023ocvp} decouples them, and SlotSSMs~\cite{jiang2024slot} use slot-wise transitions with cross-slot attention. For controllable and interaction-aware prediction, PlaySlot~\cite{villar2025playslot} adds latent-action conditioning and C-JEPA~\cite{nam2026causaljepa} uses object-level masking. These advances provide reusable states and predictors for relational adaptation. RelWorld builds on this foundation through a graph-structured plug-in for history-dependent conditioning and directed residual refinement, keeping the host frozen.

\noindent\textbf{Graph-Structured Interaction Modeling.} Graph-based dynamics models organize cross-object influence through relational computation. Interaction Networks~\cite{battaglia2016interaction} use pairwise messages for object-state updates, and R-NEM~\cite{vansteenkiste2018relational} extends such computations to visual object representations learned jointly with their interactions. NRI~\cite{kipf2018neural} jointly infers latent interaction structure and learns graph-based dynamics from observed trajectories. With learned objects as graph nodes, C-SWM~\cite{kipf2020contrastive} trains object-factored transitions contrastively, while SlotGNN~\cite{rezazadeh2024slotgnn} learns action-conditioned updates between slots. For broader structural and temporal modeling, IGNS~\cite{hoang2026improving} improves long-range propagation in physical simulation through Hamiltonian latent dynamics and multi-step training, while WorldGraph~\cite{ding2026worldgraph} models graph evolution using multi-granularity structure and transition history. Together, relation selection and propagation govern what information is exchanged and how it affects future states. RelWorld brings these roles together in a graph-structured plug-in: history-dependent discrete modes select conditioning messages, while continuous directed relations refine the predictions of a frozen host.

\begin{figure*}[t]
    \centering
    \includegraphics[width=\textwidth]{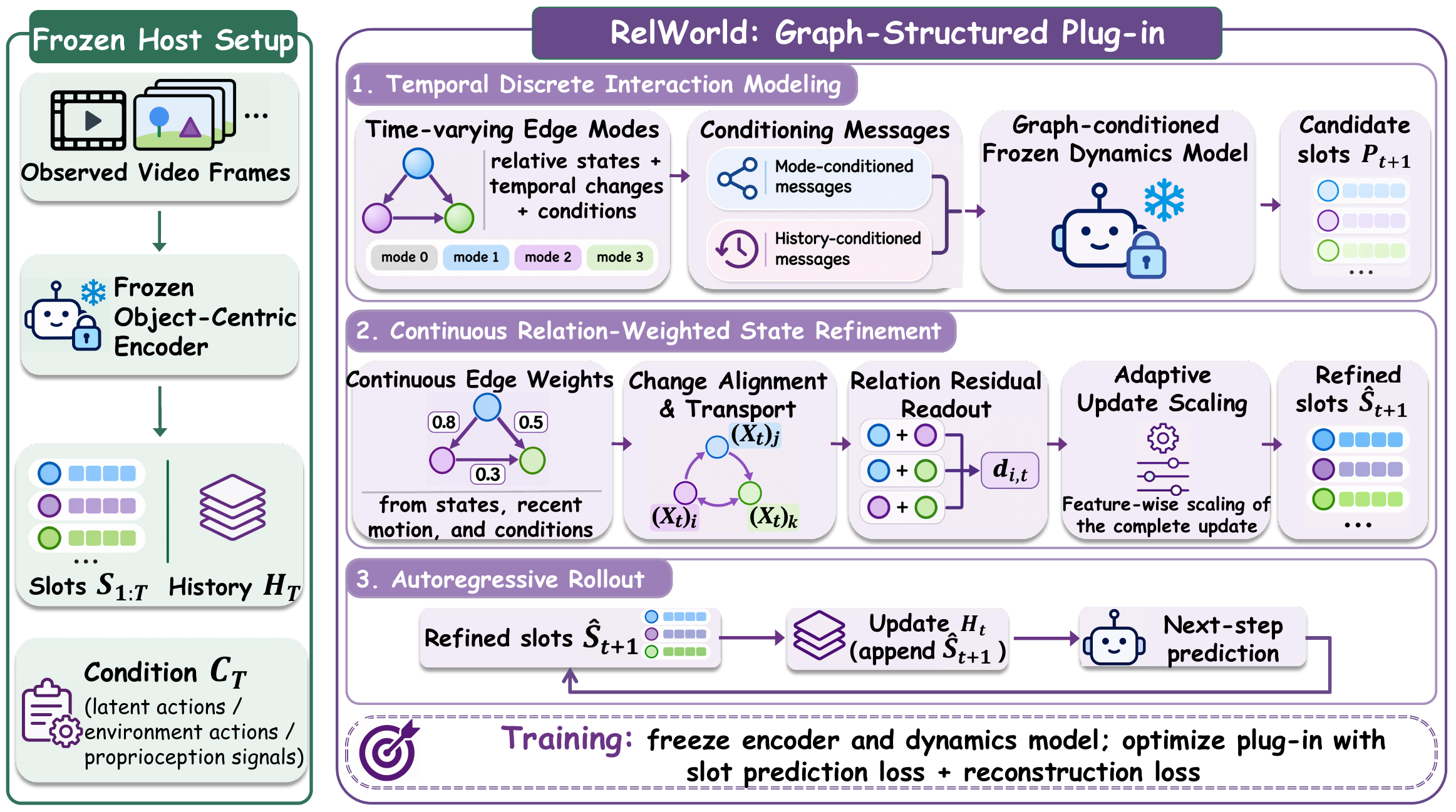}
    \caption{\textbf{Overview of RelWorld.} Temporal discrete interaction modeling constructs relation messages to condition the frozen dynamics model. Continuous relation-weighted state refinement uses directed edge weights and aligned predicted changes to correct object states, which enter subsequent autoregressive predictions. Only plug-in parameters are trained with slot prediction and reconstruction losses.}
    \label{fig:relworld_framework}
    \vspace{-10pt}
\end{figure*}

\section{Methodology}
\label{sec:methodology}

For a slot-based host, its frozen encoder maps $T$ observed frames to latent object states (slots), $\mathbf{S}_{1:T}$. At time $t$, $\mathbf{S}_t\in\mathbb{R}^{N\times d}$ contains $N$ slots of dimension $d$, with $\mathbf{s}_{i,t}$ denoting the $i$th slot, $i\in\{1,\ldots,N\}$. The frozen dynamics model $F$ predicts future states from recent history $\mathcal{H}_t$ and host conditions $\mathcal{C}_t$: inferred latent actions, environment actions, or proprioceptive inputs, when available. History starts with observed states and incorporates refined predictions. Representations, conditions, and temporal correspondence follow each host.

\Cref{fig:relworld_framework} outlines RelWorld, a plug-in that provides a graph-structured relational inductive bias through latent object graphs. Slots form nodes, with discrete edge modes selecting messages and continuous directed weights quantifying cross-object influence. \emph{Temporal discrete interaction modeling} supplies input-side conditioning to the frozen predictor. \emph{Continuous relation-weighted state refinement} uses its predicted states and changes to construct output-side corrections in the host's learned state space. Refined predictions enter the history for subsequent prediction.

\subsection{Temporal Discrete Interaction Modeling}
\label{sec:temporal_discrete_interactions}

Input-side adaptation must express evolving interactions through the frozen host's prediction inputs. A robot approaching a block before contact and retreating after a push may occupy similar relative positions, yet imply different futures. We assign each directed pair $j\!\rightarrow\!i$, $j\ne i$, a history-updated discrete mode to select the message supplied to the receiving object. Here $j$ indexes the source and $i$ the receiver. Modes can persist or switch as interactions evolve.

\subsubsection{Inferring Time-Varying Edge Modes}

Distinguishing interaction stages requires relative configuration, recent changes, and host conditions. Shared mappings of projected slots and $\mathcal{C}_t$ produce relation features $\mathbf{h}_{i,t}$ and conditioning features $\mathbf{c}_{i,t}$. We form $\mathbf{r}_{ij,t}=\mathbf{h}_{i,t}-\mathbf{h}_{j,t}$ and $\Delta\mathbf{r}_{ij,t}=\mathbf{r}_{ij,t}-\mathbf{r}_{ij,t-1}$, setting the difference to zero at the first available state.

Mode~1 forms a relation message from $\mathbf{r}_{ij,t}$ and $\mathbf{c}_{i,t}$. Modes~2 and~3 retain both inputs to preserve dependence on the current pair relation across mode changes and adapt their messages to receiver conditions within each mode. Mode~2 additionally uses source conditions as cues about the source's next change. Mode~3 uses the latest completed relative change to describe recent evolution. Mode~0 sends no additional mode message.

For mode inference, we concatenate these features into $\mathbf{e}_{ij,t}=[\mathbf{r}_{ij,t};\Delta\mathbf{r}_{ij,t};\mathbf{c}_{i,t};\mathbf{c}_{j,t}]$, where $[\,;\,]$ denotes concatenation. To track persistence and switching with a Markov transition prior~\cite{rabiner1989tutorial}, let $\mathbf{p}_{ij,t}$ denote the distribution over these modes and $\mathbf{g}_{ij,t}$ the selected mode indicator. Initialization uses the latest up to six observed states: softmax of the earliest state's mode scores gives the initial distribution, and subsequent states follow
\begin{equation}
\begin{aligned}
    \mathbf{p}_{ij,t}
      &=\operatorname{softmax}\!\left(
          f_{\mathrm{mode}}(\mathbf{e}_{ij,t})
          +\log(\boldsymbol{\Pi}^{\top}\mathbf{p}_{ij,t-1})\right),\\
    \mathbf{g}_{ij,t}
      &=\operatorname{onehot}\!\left(
          \underset{k}{\arg\max}\;p_{ij,t}^{(k)}\right).
\end{aligned}
\label{eq:temporal_mode_inference}
\end{equation}
The mode distribution is carried across predictions, and $\mathbf{g}_{ij,t}$ selects each pair's mode-specific message. The mode selector is trained using a straight-through estimator~\cite{yin2019understanding}.
\raggedbottom
The shared MLP $f_{\mathrm{mode}}$ scores modes, while the learned row-normalized transition matrix $\boldsymbol{\Pi}\in\mathbb{R}^{4\times4}$ favors persistence but allows switching.

\subsubsection{Constructing Conditioning Messages}

\noindent\textbf{Mode-Conditioned Messages.} Each non-null mode combines its prescribed inputs with the receiving object's conditions $\mathbf{c}_{i,t}$. Averaging the messages selected by $\mathbf{g}_{ij,t}$ over source objects~\cite{gilmer2017neural} gives
\begin{equation}
\begin{aligned}
    \mathbf{m}_{i,t}
      &=\frac{1}{n}\sum_{j\ne i}\Bigl[
          g_{ij,t}^{(1)}f_{\mathrm{msg}}^{(1)}(\mathbf{r}_{ij,t},\mathbf{c}_{i,t})\\
      &\quad+g_{ij,t}^{(2)}f_{\mathrm{msg}}^{(2)}(\mathbf{r}_{ij,t},\mathbf{c}_{i,t},\mathbf{c}_{j,t})\\
      &\quad+g_{ij,t}^{(3)}f_{\mathrm{msg}}^{(3)}(\mathbf{r}_{ij,t},\mathbf{c}_{i,t},\Delta\mathbf{r}_{ij,t})\Bigr].
\end{aligned}
\label{eq:mode_conditioned_messages}
\end{equation}
Here $n=\max(N-1,1)$ normalizes over sources. Each $f_{\mathrm{msg}}^{(k)}$ is the shared MLP for mode $k$, and the selected $g_{ij,t}^{(k)}$ activates its message.
Mode~0 contributes no message. Modes~1--3 use the current relation and receiver condition, with source condition or recent relative change added as the mode-specific cue.

\noindent\textbf{History-Conditioned Messages.} A parallel readout retrieves relative changes from the latest up to six available states, spanning at most five completed transitions. Matching current pair features and conditions to interval starts favors similar and recent changes. Pairwise messages formed from these changes are averaged, centered to remove their shared component, and projected to the host input space, yielding $\mathbf{m}^{\mathrm{hist}}_{i,t}$. \Cref{app:history_readout} gives the readout formulation.

The centered, projected mode message is added to $\mathbf{m}^{\mathrm{hist}}_{i,t}$ to form row $i$ of the conditioning-message matrix $\mathbf{M}_t$:
\begin{equation}
    (\mathbf{M}_t)_{i,:}^{\top}
      =\mathbf{W}_{\mathrm{msg}}\!\left(
          \mathbf{m}_{i,t}-\frac{1}{N}\sum_{j=1}^{N}\mathbf{m}_{j,t}\right)
        +\mathbf{m}^{\mathrm{hist}}_{i,t}.
\label{eq:combined_conditioning_messages}
\end{equation}
The transpose makes the object-wise conditioning vector the corresponding row of $\mathbf{M}_t$, and $\mathbf{W}_{\mathrm{msg}}$ is a shared learned projection into the dynamics model's input space.
\noindent\textbf{Graph-Conditioned Prediction.} At the slot-based Transformer interface, we add $\mathbf{M}_t$ to the latest-time input embeddings formed by summing projected slots and available conditions, before positional encoding and self-attention. The frozen dynamics model then predicts
\begin{equation}
    \mathbf{P}_{t+1}
      =F(\mathcal{H}_t,\mathcal{C}_t;\mathbf{M}_t).
\label{eq:graph_conditioned_candidate}
\end{equation}
The relation-conditioned host prediction $\mathbf{P}_{t+1}$ incorporates the selected messages and recent relative changes. Its predicted object states serve as the reference for output-side refinement in the host's learned state space.

\subsection{Continuous Relation-Weighted State Refinement}
\label{sec:continuous_relation_refinement}

Output-side adaptation refines the host's prediction within its learned state space. A robot changes its pose while a pushed block translates, and their influences can differ in strength and direction. Starting from the relation-conditioned prediction $\mathbf{P}_{t+1}$, we use continuous directed weights to transport predicted changes in learned feature coordinates, then combine them with predicted states to produce bounded residual corrections in the original state space.

\subsubsection{Learning Continuous Relation Weights}

One object's influence on another varies with the interaction. A shared encoder maps current slots, their latest completed increments $\Delta\mathbf{s}_{i,t}=\mathbf{s}_{i,t}-\mathbf{s}_{i,t-1}$, and host conditions $\mathcal{C}_t$ to context features $\mathbf{z}_{i,t}$. Its implementation is given in \cref{app:refinement_parameterization}. For each directed pair $j\!\rightarrow\!i$, the continuous weight is
\begin{equation}
\begin{aligned}
    \rho_{ij,t}
      &=\operatorname{sigmoid}\!\left(
          f_{\mathrm{edge}}(\mathbf{z}_{i,t},\mathbf{z}_{j,t},
              \mathbf{z}_{i,t}-\mathbf{z}_{j,t})\right),\\
    w_{ij,t}
      &=\frac{\rho_{ij,t}}{1+\sum_{q\ne i}\rho_{iq,t}}.
\end{aligned}
\label{eq:continuous_transport_weights}
\end{equation}
Here $f_{\mathrm{edge}}$ is a shared pairwise MLP and $\rho_{ij,t}$ is its sigmoid-gated score. The weights form a zero-diagonal directed matrix $\mathbf{W}_t$. The extra 1 provides a no-interaction reference: weak edges leave the host prediction close to its original behavior, while stronger edges transmit more influence.

\subsubsection{Refining Predicted Object States}

\noindent\textbf{Aligning Change Representations.} Comparing predicted object changes requires accounting for differences in feature magnitude and direction. Let $\mathbf{s}^{P}_{i,t+1}$ denote slot $i$ of $\mathbf{P}_{t+1}$. Its normalized change from the current slot is
\begin{equation}
    \mathbf{v}^{P}_{i,t}
      =(\mathbf{s}^{P}_{i,t+1}-\mathbf{s}_{i,t})
          \oslash\boldsymbol{\sigma}.
\label{eq:normalized_predicted_change}
\end{equation}
Here $\oslash$ denotes element-wise division, and $\boldsymbol{\sigma}\in\mathbb{R}_{>0}^{d}$ contains one standard deviation per feature dimension, precomputed from encoded slot sequences and kept fixed. This normalization balances the numerical scales across feature dimensions.

Comparable changes in different objects may appear along different latent feature directions, so direct comparison could confuse representation orientation with interaction. We therefore use an object-dependent orthogonal transformation $\mathbf{O}_{i,t}\in\mathbb{R}^{d\times d}$, predicted from $\mathbf{z}_{i,t}$, to align directions while preserving change magnitudes, separating alignment from influence strength. Its Householder parameterization~\cite{mhammedi2017efficient} is described in \cref{app:refinement_parameterization}, and $\mathbf{O}_{i,t}^{\top}$ maps corrections back to the original slot space.

To restrict graph transport to object-specific deviations, we center the transformed changes across objects, leaving the scene-wide common component in the host prediction. The resulting matrix $\mathbf{X}_t\in\mathbb{R}^{N\times d}$ is defined row-wise as
\begin{equation}
    (\mathbf{X}_t)_{i,:}
      =\left(\mathbf{O}_{i,t}\mathbf{v}^{P}_{i,t}
          -\frac{1}{N}\sum_{j=1}^{N}
            \mathbf{O}_{j,t}\mathbf{v}^{P}_{j,t}\right)^{\top}.
\label{eq:centered_transformed_changes}
\end{equation}
Each row of $\mathbf{X}_t$ therefore contains only the object's deviation from the scene-wide transformed change.
\noindent\textbf{Relation-Weighted Change Transport.} Symmetric smoothing alone treats opposite edge directions equally. We therefore combine the graph Laplacian $\mathbf{L}_t$ of $(\mathbf{W}_t+\mathbf{W}_t^{\top})/2$, which promotes smoothing among related changes~\cite{smola2003kernels}, with a directional component. Centering the antisymmetric part $(\mathbf{W}_t-\mathbf{W}_t^{\top})/2$ to zero row and column means gives $\mathbf{A}_t$, which captures unequal influence in opposite directions.

Transporting $\mathbf{X}_t$ gives the centered changes $\mathbf{Y}_t\in\mathbb{R}^{N\times d}$:
\begin{equation}
    \mathbf{Y}_t
      =(\mathbf{I}_N+\mathbf{L}_t-\mathbf{A}_t)^{-1}\mathbf{X}_t.
\label{eq:weighted_change_transport}
\end{equation}
Here $\mathbf{I}_N$ is the $N\times N$ identity matrix, anchoring the solution to $\mathbf{X}_t$. $\mathbf{L}_t$ smooths related changes and $-\mathbf{A}_t$ transmits unequal directional influence.

The difference $\mathbf{Y}_t-\mathbf{X}_t$ isolates the graph-induced correction. Mapping it back through $\mathbf{O}_{i,t}^{\top}$ and scaling each feature dimension gives the change-transport residual $\mathbf{r}^{\mathrm{tr}}_{i,t}\in\mathbb{R}^{d}$:
\begin{equation}
    \mathbf{r}^{\mathrm{tr}}_{i,t}
      =\boldsymbol{\gamma}\odot\mathbf{O}_{i,t}^{\top}
          (\mathbf{Y}_t-\mathbf{X}_t)_{i,:}^{\top}.
\label{eq:transport_residual}
\end{equation}
Here $\odot$ denotes element-wise multiplication, and $\boldsymbol{\gamma}\in(-1,1)^d$ contains learned feature-wise scaling weights, shared across objects and time. This change-based residual is combined with predicted-state information below. Its parameterization is specified in \cref{app:refinement_parameterization}.

\noindent\textbf{Relation Residual Readout.} The same predicted change can imply different corrections depending on neighboring predicted states. We therefore aggregate normalized pairwise state messages $\mathbf{a}^{\mathrm{pair}}_{i,t}=\sum_{j\ne i}f_{\mathrm{pair}}(\overline{\mathbf{s}}^{P}_{i,t+1},\overline{\mathbf{s}}^{P}_{j,t+1})$, where $f_{\mathrm{pair}}$ is a shared pairwise MLP, $\overline{\mathbf{s}}^{P}_{i,t+1}=(\mathbf{s}^{P}_{i,t+1}-\boldsymbol{\mu})\oslash\boldsymbol{\sigma}$, and $\boldsymbol{\mu}$ is the fixed feature-wise mean. A shared readout MLP $f_{\mathrm{node}}$ combines this context with object $i$'s prediction, increment, and conditions. Together with the graph-induced transport residual, it produces the bounded total correction:
\begin{equation}
    \mathbf{d}_{i,t}
      =\kappa\boldsymbol{\sigma}\odot\tanh\!\left(
          f_{\mathrm{node}}(\mathbf{a}^{\mathrm{pair}}_{i,t},
              \overline{\mathbf{s}}^{P}_{i,t+1},\Delta\mathbf{s}_{i,t},\mathcal{C}_t)
          +\mathbf{r}^{\mathrm{tr}}_{i,t}\right).
\label{eq:candidate_graph_residual}
\end{equation}
Here $\kappa>0$ bounds the normalized correction combining the predicted-state readout and transport residual. Multiplication by $\boldsymbol{\sigma}$ restores the slot feature scale.

\noindent\textbf{Context-Adaptive Update Scaling.} Relation refinement yields a corrected proposal whose changes can differ in reliability across feature dimensions. We therefore use the previous state as a reference to adapt the update in each feature dimension. A shared MLP predicts feature-wise scales $\boldsymbol{\lambda}_{i,t}\in[0,2]^d$ from motion and relation context, with parameterization in \cref{app:update_scaling}, giving the anchored update
\begin{equation}
\begin{aligned}
    \widehat{\mathbf{s}}_{i,t+1}
      &=(\mathbf{1}-\boldsymbol{\lambda}_{i,t})\odot\mathbf{s}_{i,t}\\
      &\quad+\boldsymbol{\lambda}_{i,t}\odot
          (\mathbf{s}^{P}_{i,t+1}+\mathbf{d}_{i,t}).
\end{aligned}
\label{eq:combined_graph_correction}
\end{equation}
When $\boldsymbol{\lambda}_{i,t}=\mathbf{1}$, the corrected proposal is retained. Smaller values keep more of the current state, while larger values allow bounded amplification. The refined slots extend $\mathcal{H}_t$ for subsequent mode inference and dynamics prediction. Repeating the procedure generates the future trajectory autoregressively.

\subsection{Training and Inference}
\label{sec:plugin_training}

We post-train only the plug-in, with gradients passing through the frozen host. For a training horizon $H$, refined predictions $\widehat{\mathbf{S}}_{T+1:T+H}$ are supervised by future states $\mathbf{S}_{T+1:T+H}$ from the frozen encoder and the corresponding images:
\begin{equation}
    \ell_{\mathrm{pred}}
      =\beta\ell_{\mathrm{slot}}+(1-\beta)\ell_{\mathrm{rec}}.
\label{eq:plugin_objective}
\end{equation}
Here $\beta\in(0,1)$ balances $\ell_{\mathrm{slot}}$, the mean squared slot error normalized by $\boldsymbol{\sigma}$, and $\ell_{\mathrm{rec}}$, the reconstruction loss on decoded predictions. \Cref{app:prediction_supervision} gives the normalized loss. During inference, observed slots initialize history and mode distributions. Refined predictions extend the history autoregressively.

\begin{table*}[!t]
    \centering
    \captionsetup{skip=4pt}
    \caption{Video prediction results on four datasets. PSNR is reported in dB and SSIM in \%. LPIPS values are multiplied by $1{,}000$. Higher is better for PSNR and SSIM, and lower is better for LPIPS. Shaded rows denote our plug-in, and bold values indicate the best reported result within each host-model group.}
    \label{tab:video_prediction}
    \footnotesize
    \setlength{\tabcolsep}{1.5pt}
    \renewcommand{\arraystretch}{1.2}
    \begin{tabularx}{\textwidth}{@{}l*{12}{>{\centering\arraybackslash}X}@{}}
        \toprule
        \multirow{2}{*}{\textbf{Method}}
        & \multicolumn{3}{c}{\textbf{ButtonPress}}
        & \multicolumn{3}{c}{\textbf{Sketchy}}
        & \multicolumn{3}{c}{\textbf{BlockPush}}
        & \multicolumn{3}{c}{\textbf{Grid}} \\
        \cmidrule(lr){2-4}\cmidrule(lr){5-7}\cmidrule(lr){8-10}\cmidrule(lr){11-13}
        & PSNR $\uparrow$ & SSIM $\uparrow$ & LPIPS $\downarrow$
        & PSNR $\uparrow$ & SSIM $\uparrow$ & LPIPS $\downarrow$
        & PSNR $\uparrow$ & SSIM $\uparrow$ & LPIPS $\downarrow$
        & PSNR $\uparrow$ & SSIM $\uparrow$ & LPIPS $\downarrow$ \\
        \midrule
        SlotFormer
        & 19.40 & 75.46 & 106.49
        & 22.15 & 75.92 & 73.50
        & 17.42 & 75.91 & 134.73
        & 18.84 & 75.43 & 199.84 \\
        SlotFormer + C-SWM
        & 19.97 & 77.48 & 102.06
        & 22.26 & 76.53 & 71.69
        & 18.01 & 77.36 & 141.71
        & 18.68 & 70.97 & 214.69 \\
        SlotFormer + LoRA
        & 19.86 & 76.36 & 100.19
        & 22.21 & 76.33 & 72.88
        & 17.93 & 77.60 & 138.92
        & 18.54 & 71.20 & 217.19 \\
        SlotFormer + IGNS
        & 20.10 & 77.62 & 101.34
        & 22.29 & 76.50 & 72.28
        & 17.29 & 69.96 & 162.83
        & 18.52 & 70.64 & 214.77 \\
        SlotFormer + Frame2Freq
        & 19.98 & 77.86 & 100.04
        & 22.21 & 76.40 & 72.35
        & 17.98 & 77.95 & 135.67
        & 18.24 & 71.66 & 218.18 \\
        SlotFormer + VAPT
        & 19.88 & 77.10 & 103.13
        & 22.22 & 76.39 & 72.57
        & 17.86 & 77.97 & 135.73
        & 18.59 & 72.80 & 216.08 \\
        SlotFormer + DyFN
        & 19.38 & 75.39 & 106.58
        & 22.18 & 76.23 & 72.77
        & 17.42 & 75.65 & 135.51
        & 18.56 & 74.99 & 204.63 \\
        \rowcolor{pluginrow}
        \textbf{SlotFormer + RelWorld}
        & \textbf{20.56} & \textbf{79.68} & \textbf{96.15}
        & \textbf{23.41} & \textbf{80.35} & \textbf{62.06}
        & \textbf{18.24} & \textbf{80.22} & \textbf{122.95}
        & \textbf{20.14} & \textbf{78.04} & \textbf{138.74} \\
        \midrule
        PlaySlot
        & 26.02 & 87.67 & 25.30
        & 24.06 & 80.27 & 58.68
        & 21.43 & 88.92 & 66.64
        & 45.93 & 98.87 & 3.14 \\
        PlaySlot + C-SWM
        & 28.60 & 92.37 & 15.48
        & 24.41 & 81.16 & 58.55
        & 21.59 & 89.39 & 66.23
        & 51.59 & 99.40 & 2.10 \\
        PlaySlot + LoRA
        & 30.30 & 94.44 & 13.08
        & 24.38 & 81.14 & 59.25
        & 21.73 & 89.81 & 65.58
        & 51.61 & 99.39 & 2.31 \\
        PlaySlot + IGNS
        & 27.46 & 90.36 & 20.13
        & 24.45 & 81.17 & 63.07
        & 21.63 & 89.46 & 65.95
        & 50.00 & 99.27 & 2.44 \\
        PlaySlot + Frame2Freq
        & 30.16 & 94.14 & 13.50
        & 24.40 & 81.14 & 59.50
        & 21.76 & 89.89 & 65.04
        & 51.45 & 99.39 & 2.12 \\
        PlaySlot + VAPT
        & 28.29 & 91.55 & 17.31
        & 24.40 & 81.08 & 59.83
        & 21.61 & 89.48 & 66.13
        & 51.88 & 99.43 & 1.98 \\
        PlaySlot + DyFN
        & 26.11 & 87.78 & 25.04
        & 24.18 & 80.57 & 57.80
        & 20.87 & 87.86 & 72.09
        & 45.46 & 98.80 & 3.38 \\
        \rowcolor{pluginrow}
        \textbf{PlaySlot + RelWorld}
        & \textbf{31.24} & \textbf{95.19} & \textbf{11.08}
        & \textbf{25.23} & \textbf{83.97} & \textbf{53.47}
        & \textbf{22.19} & \textbf{90.47} & \textbf{63.17}
        & \textbf{52.98} & \textbf{99.46} & \textbf{1.92} \\
        \midrule
        FLAM
        & 26.05 & 90.51 & 22.70
        & 24.86 & 81.93 & 75.26
        & 25.02 & 94.72 & 44.10
        & 45.22 & 98.94 & 2.62 \\
        FLAM + C-SWM
        & 25.96 & 90.37 & 24.16
        & 24.77 & 81.61 & 77.34
        & 25.08 & 94.77 & 45.07
        & 44.56 & 98.87 & 4.49 \\
        FLAM + LoRA
        & 25.81 & 90.08 & 26.27
        & 24.79 & 81.69 & 75.08
        & 24.98 & 94.71 & 45.41
        & 44.52 & 98.88 & 3.64 \\
        FLAM + IGNS
        & 25.91 & 90.34 & 23.92
        & 24.75 & 81.53 & 76.71
        & 25.07 & 94.75 & 44.82
        & 43.93 & 98.74 & 5.36 \\
        FLAM + Frame2Freq
        & 25.88 & 90.27 & 23.88
        & 24.82 & 81.80 & 74.61
        & 24.95 & 94.69 & 45.68
        & 43.99 & 98.78 & 5.08 \\
        FLAM + VAPT
        & 25.88 & 90.25 & 23.50
        & 24.70 & 81.42 & 76.71
        & 24.91 & 94.64 & 46.60
        & 44.68 & 98.87 & 2.75 \\
        FLAM + DyFN
        & 26.05 & 90.47 & 22.65
        & 24.82 & 81.80 & 75.00
        & 24.94 & 94.66 & 45.72
        & 45.14 & 98.93 & 2.69 \\
        \rowcolor{pluginrow}
        \textbf{FLAM + RelWorld}
        & \textbf{29.30} & \textbf{94.45} & \textbf{14.71}
        & \textbf{26.99} & \textbf{87.51} & \textbf{55.21}
        & \textbf{26.39} & \textbf{95.61} & \textbf{40.66}
        & \textbf{58.92} & \textbf{99.39} & \textbf{2.34} \\
        \bottomrule
    \end{tabularx}
    \vspace{-8pt}
\end{table*}

\section{Experiments}
\label{sec:experiments}

\subsection{Experimental Setup}
\label{sec:experimental_setup}

\noindent\textbf{Datasets.} We evaluate three task families. (1) \emph{Video prediction:} ButtonPress~\cite{yu2020metaworld} and BlockPush~\cite{li2020towards,villar2025playslot} contain simulated robot--object interactions, Sketchy~\cite{cabi2020sketchy} contains real robot videos, and Grid~\cite{villar2025playslot} provides synthetic two-object motion. We measure prediction quality with PSNR~\cite{hore2010psnr}, SSIM~\cite{wang2004ssim}, and LPIPS~\cite{zhang2018lpips}. (2) \emph{Physical scene understanding:} CLEVRER~\cite{yi2020clevrer} evaluates descriptive, explanatory, predictive, and counterfactual questions, while Physion~\cite{bear2021physion} evaluates whether two designated objects will make contact. We report question- and option-level accuracies on CLEVRER and contact accuracy on Physion. (3) \emph{Goal-conditioned planning:} PushT~\cite{chi2025diffusionpolicy} requires pushing a T-shaped block to a target pose, while Rope and Granular~\cite{zhang2024adaptigraph} require manipulating deformable objects and granular material toward target configurations. We report success rate on PushT and Chamfer distance~\cite{fan2017pointset} on Rope and Granular.

\begin{figure}[!t]
    \centering
    \captionsetup{skip=5pt}
    \includegraphics[width=\columnwidth]{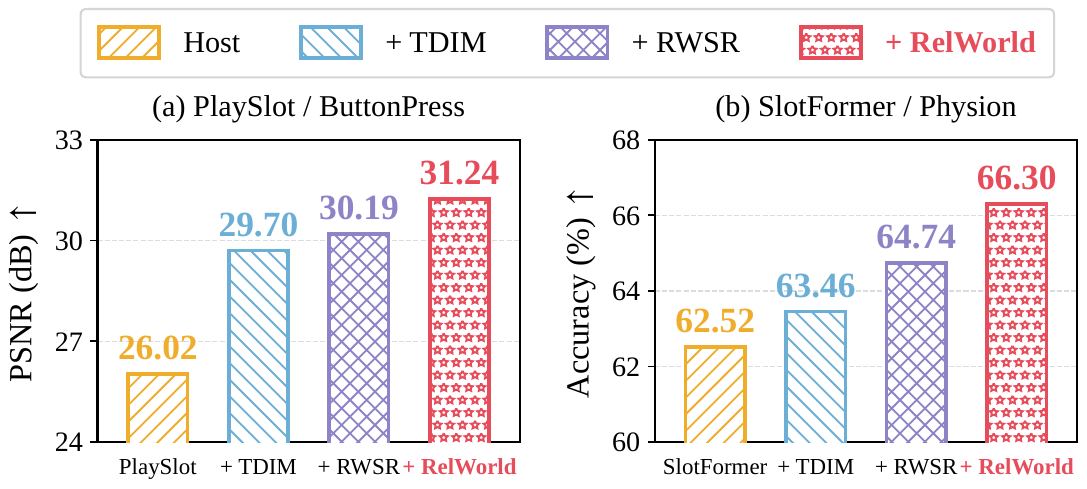}
    \caption{\textbf{Component ablations.} TDIM (temporal discrete interaction modeling), RWSR (relation-weighted state refinement), and RelWorld on (a) PlaySlot / ButtonPress and (b) SlotFormer / Physion. Higher is better.}
    \label{fig:component_ablation}
    \vspace{-2.68pt}
\end{figure}

\noindent\textbf{Baselines.} \emph{Hosts.} We compare each host with its unmodified version: PlaySlot~\cite{villar2025playslot}, SlotFormer~\cite{wu2023slotformer}, and FLAM~\cite{wang2026factored} for video prediction, SlotFormer and C-JEPA~\cite{nam2026causaljepa} for physical scene understanding, and C-JEPA, DINO-WM~\cite{zhou2025dinowm}, and DDP-WM~\cite{yin2026ddpwm} for planning. Beyond slot-based hosts, we use FLAM’s factor representations, pooled patch-region features from DINO-WM, and selected patch features from DDP-WM as graph nodes to assess relational adaptation without explicit object slots. \emph{Plug-in Baselines.} C-SWM~\cite{kipf2020contrastive} and IGNS~\cite{hoang2026improving} provide graph-based interaction comparisons, LoRA~\cite{hu2022lora} provides a low-rank adaptation baseline, and Frame2Freq~\cite{ponbagavathi2026frame2freq}, VAPT~\cite{le2026revisit}, and DyFN~\cite{lyu2026streamingdepth} represent temporal--spectral, prompt-based, and feature-modulation adaptation, respectively. All plug-ins are post-trained with the host components frozen.

\subsection{Cross-Model and Cross-Task Adaptation}
\label{sec:main_results}

\begin{table*}[!t]
    \centering
    \captionsetup{skip=4pt}
    \caption{Physical scene understanding on CLEVRER VQA and Physion contact prediction. All values are accuracies (\%), with higher being better. CLEVRER reports per-option and per-question accuracy, where a question is correct only when all its options are correct. Shaded rows denote RelWorld, and bold values mark the best result in each host group.}
    \label{tab:clevrer_vqa}
    \footnotesize
    \setlength{\tabcolsep}{1.5pt}
    \renewcommand{\arraystretch}{1.1}
    \begin{tabularx}{\textwidth}{@{}l*{9}{>{\centering\arraybackslash}X}@{}}
        \toprule
        \multirow{3}{*}{\textbf{Method}}
        & \multicolumn{8}{c}{\textbf{CLEVRER}}
        & \textbf{Physion} \\
        \cmidrule(lr){2-9}\cmidrule(lr){10-10}
        & Average
        & \multicolumn{2}{c}{Counterfactual}
        & \multicolumn{2}{c}{Explanatory}
        & \multicolumn{2}{c}{Predictive}
        & \multirow{2}{*}{Descriptive}
        & \multirow{2}{*}{Accuracy} \\
        \cmidrule(lr){2-2}\cmidrule(lr){3-4}\cmidrule(lr){5-6}\cmidrule(lr){7-8}
        & per que. & per opt. & per que. & per opt. & per que. & per opt. & per que. & & \\
        \midrule
        SlotFormer
        & 91.80 & 89.95 & 71.82 & 97.63 & 93.47 & 95.50 & 91.54 & 94.95
        & 62.52 \\
        SlotFormer + C-SWM
        & 91.36 & 89.35 & 70.65 & 97.11 & 92.07 & 95.67 & 91.82 & 94.73
        & 63.12 \\
        SlotFormer + LoRA
        & 91.47 & 89.87 & 71.87 & 97.52 & 93.13 & 95.35 & 91.17 & 94.56
        & 63.49 \\
        SlotFormer + IGNS
        & 91.16 & 89.18 & 70.45 & 97.16 & 92.08 & 95.46 & 91.48 & 94.52
        & 63.77 \\
        SlotFormer + Frame2Freq
        & 90.83 & 87.33 & 65.83 & 96.47 & 90.23 & 95.64 & 91.96 & 95.09
        & 63.12 \\
        SlotFormer + VAPT
        & 91.45 & 89.87 & 71.81 & 97.60 & 93.23 & 95.70 & 91.85 & 94.48
        & 63.03 \\
        SlotFormer + DyFN
        & 91.93 & 90.65 & 73.61 & 97.93 & 94.11 & 95.98 & 92.32 & 94.68
        & 62.29 \\
        \rowcolor{pluginrow}
        \textbf{SlotFormer + RelWorld}
        & \textbf{92.46} & \textbf{90.81} & \textbf{74.32}
        & \textbf{98.12} & \textbf{94.59}
        & \textbf{96.06} & \textbf{92.55} & \textbf{95.21}
        & \textbf{66.30} \\
        \midrule
        C-JEPA
        & 88.16 & 84.64 & 59.49 & 95.81 & 88.22 & 92.66 & 86.65 & 93.11
        & 63.15 \\
        C-JEPA + C-SWM
        & 88.61 & 88.49 & 68.24 & 96.54 & 90.26 & 92.27 & 85.66 & 92.00
        & 63.57 \\
        C-JEPA + LoRA
        & 88.84 & 88.25 & 67.61 & 96.48 & 90.23 & 92.44 & 85.86 & 92.42
        & 61.78 \\
        C-JEPA + IGNS
        & 89.23 & 89.30 & 70.61 & 96.77 & 91.03 & 93.01 & 86.87 & 92.26
        & 62.92 \\
        C-JEPA + Frame2Freq
        & 88.31 & 87.61 & 66.01 & 96.27 & 89.64 & 91.19 & 83.86 & 92.17
        & 62.41 \\
        C-JEPA + VAPT
        & 90.06 & 89.61 & 71.05 & 97.43 & 92.87 & 92.94 & 86.98 & 93.06
        & 62.81 \\
        C-JEPA + DyFN
        & 89.44 & 87.39 & 66.07 & 96.60 & 90.85 & 92.13 & 85.38 & 93.45
        & 63.09 \\
        \rowcolor{pluginrow}
        \textbf{C-JEPA + RelWorld}
        & \textbf{91.19} & \textbf{90.53} & \textbf{73.39}
        & \textbf{97.82} & \textbf{94.17}
        & \textbf{94.05} & \textbf{88.92} & \textbf{93.90}
        & \textbf{64.22} \\
        \bottomrule
    \end{tabularx}
    \vspace{-5pt}
\end{table*}

\begin{table}[!t]
    \centering
    \vspace*{1.62pt}
    \captionsetup{skip=4pt}
    \caption{Goal-conditioned planning on PushT, Rope, and Granular. PushT reports success rate (\%), while Rope and Granular report Chamfer distance to the target configuration. Shaded rows denote RelWorld, and bold values mark the best result in each host group.}
    \label{tab:pusht_planning}
    \small
    \setlength{\tabcolsep}{4pt}
    \renewcommand{\arraystretch}{1.0173}
    \begin{tabularx}{\columnwidth}{@{}Xccc@{}}
        \toprule
        \textbf{Method} & \textbf{PushT} $\uparrow$ & \textbf{Rope} $\downarrow$ & \textbf{Granular} $\downarrow$ \\
        \midrule
        C-JEPA & 86.00 & 0.6396 & 0.6255 \\
        C-JEPA + C-SWM & 88.67 & 0.4721 & 0.3975 \\
        C-JEPA + LoRA & 86.00 & 0.5623 & 0.5252 \\
        C-JEPA + IGNS & 85.33 & 0.6086 & 0.5910 \\
        C-JEPA + Frame2Freq & 86.67 & 0.4956 & 0.5462 \\
        C-JEPA + VAPT & 86.67 & 0.5529 & 0.5603 \\
        C-JEPA + DyFN & 87.33 & 0.7326 & 0.6173 \\
        \rowcolor{pluginrow}
        \textbf{C-JEPA + RelWorld} & \textbf{92.00} & \textbf{0.4112} & \textbf{0.3166} \\
        \midrule
        DINO-WM & 88.67 & 0.6147 & 0.2630 \\
        DINO-WM + C-SWM & 88.00 & 0.7362 & 0.2298 \\
        DINO-WM + LoRA & 87.33 & 0.7273 & 0.2407 \\
        DINO-WM + IGNS & 90.00 & 0.6903 & 0.2052 \\
        DINO-WM + Frame2Freq & 89.33 & 0.5236 & 0.2358 \\
        DINO-WM + VAPT & 87.33 & 0.5122 & 0.2111 \\
        DINO-WM + DyFN & 88.00 & 0.7519 & 0.2166 \\
        \rowcolor{pluginrow}
        \textbf{DINO-WM + RelWorld} & \textbf{91.33} & \textbf{0.4850} & \textbf{0.1927} \\
        \midrule
        DDP-WM & 88.67 & 0.4375 & 0.2183 \\
        DDP-WM + C-SWM & 89.00 & 0.6190 & 0.2009 \\
        DDP-WM + LoRA & 89.00 & 0.4492 & 0.2262 \\
        DDP-WM + IGNS & 87.00 & 0.4298 & 0.2011 \\
        DDP-WM + Frame2Freq & 88.00 & 0.8211 & 0.2014 \\
        DDP-WM + VAPT & 90.00 & 0.4973 & 0.2010 \\
        DDP-WM + DyFN & 90.00 & 0.4935 & 0.2144 \\
        \rowcolor{pluginrow}
        \textbf{DDP-WM + RelWorld} & \textbf{92.00} & \textbf{0.3409} & \textbf{0.1840} \\
        \bottomrule
    \end{tabularx}
    \vspace{-22pt}
\end{table}

\noindent\textbf{Video Prediction.}
\label{sec:video_prediction}
To assess relational plug-in adaptation, we compare future-frame quality across pretrained hosts. \Cref{tab:video_prediction} shows gains in all twelve host--dataset pairs, with a mean LPIPS reduction of 21.17\% relative to the unmodified hosts, reaching 56.21\% for PlaySlot on ButtonPress. The benefit extends to real robot videos, RelWorld improves FLAM's Sketchy PSNR by 2.13\,dB and reduces LPIPS by 26.64\%. Against Frame2Freq, the best plug-in by average LPIPS, RelWorld achieves a further 19.47\% mean reduction. Several plug-ins regress on FLAM, highlighting the need for useful conditioning and state updates compatible with the frozen host. RelWorld uses relational messages projected to host inputs and bounded corrections in the learned state space, enabling effective adaptation across different pretrained host architectures.

\noindent\textbf{Physical Scene Understanding.}
\label{sec:visual_question_answering}
Physical scene understanding tests reasoning about future events and object-interaction outcomes. RelWorld improves every reported host metric in \cref{tab:clevrer_vqa}, with gains of $3.78\%$ on SlotFormer Physion and $13.90\%$ on C-JEPA counterfactual per-question accuracy. Across hosts and competing plug-ins, RelWorld achieves mean absolute gains of $1.60\%$ in CLEVRER average per-question accuracy and $2.31\%$ in Physion contact accuracy. The improvements on counterfactual questions and contact prediction indicate benefits for reasoning about alternative and future interactions, beyond reconstructing video frames.

\noindent\textbf{Goal-Conditioned Planning.}
\label{sec:planning}
Goal-conditioned planning requires predicted interactions to support effective action selection. As shown in \cref{tab:pusht_planning}, RelWorld raises C-JEPA PushT success by $6.00\%$ and reduces its Rope and Granular Chamfer distances by $35.71\%$ and $49.38\%$, respectively. The gains extend to both patch-based hosts, DINO-WM and DDP-WM, across all three tasks. Against other plug-ins, RelWorld achieves a $3.80\%$ mean absolute PushT success gain and $28.59\%$ and $21.54\%$ mean relative Chamfer reductions on Rope and Granular. With the host's planning procedure unchanged, these results suggest that improved state rollouts can support action selection across rigid, deformable, and particulate manipulation.

\subsection{Ablation Study}
\label{sec:ablation_study}

\begin{figure*}[t]
    \centering
    \captionsetup{skip=3pt}
    \includegraphics[width=0.94\textwidth]{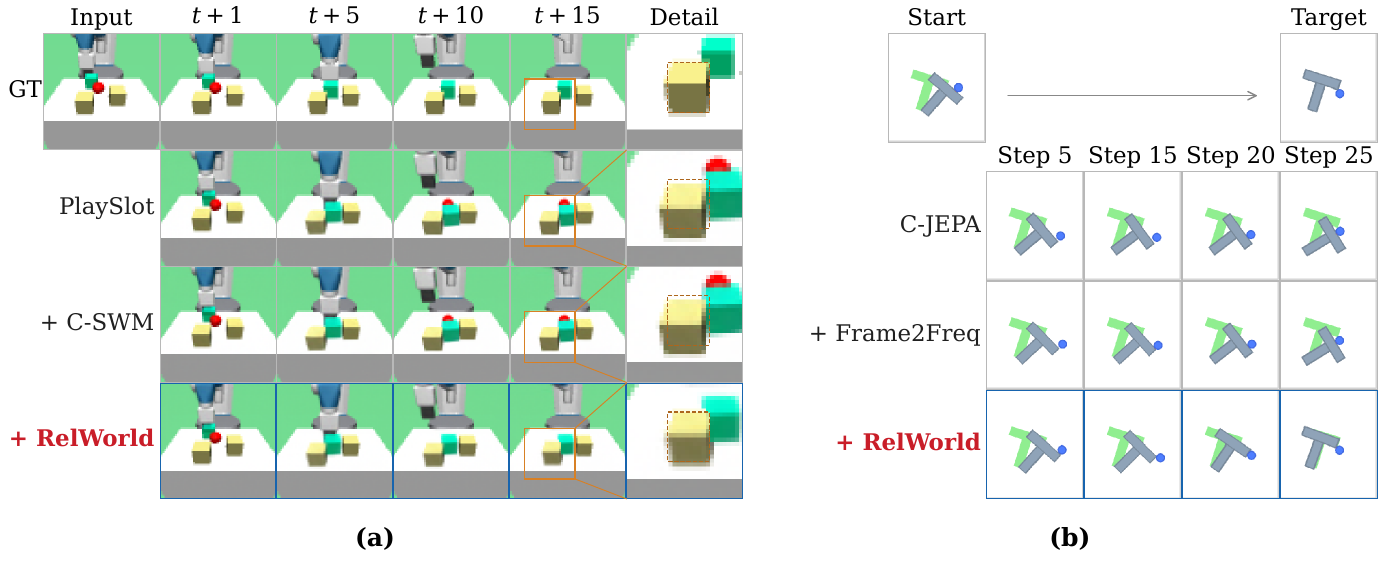}
    \caption{\textbf{Video prediction and executed planning with RelWorld.} (a) BlockPush predictions from PlaySlot, PlaySlot + C-SWM, and PlaySlot + RelWorld, with enlarged regions at $t+15$. (b) Executed PushT trajectories from C-JEPA, C-JEPA + Frame2Freq, and C-JEPA + RelWorld, starting from the same initial state toward the same requested goal. Snapshots show environment steps 5, 15, 20, and 25.}
    \label{fig:qualitative_blockpush_pusht}
    \vspace{-10pt}
\end{figure*}
To isolate the contributions of the two relational components, we compare temporal discrete interaction modeling (TDIM), relation-weighted state refinement (RWSR), and their combination on two host--task pairs. The results in \cref{fig:component_ablation} show that both components improve their hosts, with RWSR giving the stronger standalone gain on Physion ($2.22\%$ versus $0.94\%$ for TDIM), while their combination achieves the best scores, including a $5.22$\,dB ButtonPress PSNR gain and a $3.78\%$ Physion gain.

\subsection{Qualitative Results}
\label{sec:qualitative_results}
To make the effect of relational refinement concrete, we examine one video-prediction rollout and one executed planning trajectory. \Cref{fig:qualitative_blockpush_pusht} shows that on BlockPush, RelWorld places the yellow block closer to the ground-truth outline and removes the red-ball artifact retained by the comparison predictions. On PushT, it moves the circular pusher into effective contact before step~20 and then rotates and translates the T-shaped block toward the goal, whereas the comparison methods remain on the wrong side without the required rotation. Together, these examples show benefits for visual consistency and goal-directed control.

\subsection{Training Efficiency}
\label{sec:training_efficiency}

\noindent\textbf{Cost Relative to Host Training.}
To measure the cost of adapting a frozen host, we consider three representative settings from video prediction and physical scene understanding. \Cref{tab:relative_training_cost} compares full host dynamics training with RelWorld post-training. The plug-in requires only $2.06\%$--$4.68\%$ of the corresponding host-training time, averaging $3.07\%$. These results show that relational adaptation can improve existing predictors at a small fraction of their original dynamics-training cost.

\suppressfloats[t]
\begin{table}[t]
    \centering
    \caption{Training cost of the original host dynamics model and RelWorld post-training.}
    \label{tab:relative_training_cost}
    \small
    \setlength{\tabcolsep}{3pt}
    \renewcommand{\arraystretch}{1.15}
    \begin{tabularx}{\columnwidth}{@{}Xccc@{}}
        \toprule
        \textbf{Host / Dataset} & \textbf{Host training} & \textbf{RelWorld} & \textbf{Ratio} \\
        \midrule
        SlotFormer / BlockPush & 128 h 1 min & 2 h 38 min & 2.06\% \\
        FLAM / Grid & 41 h 18 min & 1 h 56 min & 4.68\% \\
        C-JEPA / Physion & 13 h 30 min & 20 min & 2.47\% \\
        \bottomrule
    \end{tabularx}
\end{table}

\begin{table}[t]
    \centering
    \captionsetup{skip=5pt}
    \caption{Training-step time on SlotFormer / Grid (s, $\downarrow$).}
    \label{tab:plugin_training_step_time}
    \small
    \setlength{\tabcolsep}{1.8pt}
    \renewcommand{\arraystretch}{1.2}
    \begin{tabular*}{\columnwidth}{@{\extracolsep{\fill}}ccccccc@{}}
        \toprule
        C-SWM & LoRA & IGNS & Frame2Freq & VAPT & DyFN
        & \cellcolor{pluginrow}\textbf{RelWorld} \\
        \midrule
        0.26 & \textbf{0.25} & 0.40 & 0.35 & 0.34 & 0.37
        & \cellcolor{pluginrow}0.28 \\
        \bottomrule
    \end{tabular*}
    \vspace{-4pt}
\end{table}

\noindent\textbf{Comparison with Other Plug-ins.}
We measure training-step time on SlotFormer / Grid, including forward and backward passes and parameter updates, and report the average over 100 steps (\cref{tab:plugin_training_step_time}). RelWorld takes $0.28$\,s per step, $16.36\%$--$29.01\%$ less than IGNS, VAPT, and DyFN, and $0.07$\,s less than Frame2Freq. Compared with LoRA, the fastest measured plug-in, its additional $0.03$\,s per step brings a $1.60$\,dB PSNR gain and $36.12\%$ lower LPIPS (\cref{tab:video_prediction}). The additional relational computation thus yields stronger predictions with a moderate training-step cost.

\section{Conclusion}
\vspace{2.69pt}
\begingroup
\widowpenalties 3 10000 10000 0\relax
In this paper, we study how relational inductive biases can be introduced into pretrained object-centric world models through a plug-in interface. We introduce RelWorld, which combines history-dependent discrete interaction modes for input-side message routing with continuous directed state refinement for output-side correction across existing host representations. Extensive experiments across six pretrained hosts and three task families show consistent improvements over the corresponding unmodified models in video prediction, physical scene understanding, and goal-conditioned planning, while requiring less than 5\% of the host dynamics-training time for additional adaptation. RelWorld provides a practical framework for extending pretrained world models with structured interaction reasoning and opens future directions for more general relational adaptation across host architectures, longer prediction horizons, and downstream reasoning and control tasks.\par
\endgroup

\section{LLM Usage Statement}
In this study, we used GPT-6.1 to polish the manuscript and assist with code development and experimental implementation. All AI-polished text and AI-assisted code were reviewed by all authors to ensure their accuracy and clarity.
{
    \small
    \bibliographystyle{ieeenat_fullname}
    \bibliography{main}

@inproceedings{villar2025playslot,
  title = {Playslot: Learning inverse latent dynamics for controllable object-centric video prediction and planning},
  author = {Villar-Corrales, Angel and Behnke, Sven},
  booktitle = {Proceedings of the 42nd International Conference on Machine Learning},
  volume = {267},
  series = {Proceedings of Machine Learning Research},
  pages = {61534--61563},
  publisher = {PMLR},
  year = {2025}
}

@inproceedings{wu2023slotformer,
  title = {Slotformer: Unsupervised visual dynamics simulation with object-centric models},
  author = {Wu, Ziyi and Dvornik, Nikita and Greff, Klaus and Kipf, Thomas and Garg, Animesh},
  booktitle = {International Conference on Learning Representations},
  year = {2023}
}

@inproceedings{wang2026factored,
  title = {Factored latent action world models},
  author = {Wang, Zizhao and Shi, Chang and Hu, Jiaheng and Rohling, Kevin and Mart{\'i}n-Mart{\'i}n, Roberto and Zhang, Amy and Stone, Peter},
  booktitle = {Proceedings of the 43rd International Conference on Machine Learning},
  year = {2026}
}

@inproceedings{nam2026causaljepa,
  title = {Causal-JEPA: Learning World Models through  Object-Level Latent Masking},
  author = {Nam, Heejeong and Le Lidec, Quentin and Maes, Lucas and LeCun, Yann and Balestriero, Randall},
  booktitle = {Proceedings of the 43rd International Conference on Machine Learning},
  year = {2026}
}

@inproceedings{zhou2025dinowm,
  title = {Dino-wm: World models on pre-trained visual features enable zero-shot planning},
  author = {Zhou, Gaoyue and Pan, Hengkai and LeCun, Yann and Pinto, Lerrel},
  booktitle = {Proceedings of the 42nd International Conference on Machine Learning},
  volume = {267},
  series = {Proceedings of Machine Learning Research},
  pages = {79115--79135},
  publisher = {PMLR},
  year = {2025}
}

@inproceedings{yin2026ddpwm,
  title = {Ddp-wm: Disentangled dynamics prediction for efficient world models},
  author = {Yin, Shicheng and Yin, Kaixuan and Chen, Weixing and Liu, Yang and Li, Guanbin and Lin, Liang},
  booktitle = {Proceedings of the 43rd International Conference on Machine Learning},
  year = {2026}
}

@inproceedings{yu2020metaworld,
  title = {Meta-world: A benchmark and evaluation for multi-task and meta reinforcement learning},
  author = {Yu, Tianhe and Quillen, Deirdre and He, Zhanpeng and Julian, Ryan and Hausman, Karol and Finn, Chelsea and Levine, Sergey},
  booktitle = {Proceedings of the Conference on Robot Learning},
  volume = {100},
  series = {Proceedings of Machine Learning Research},
  pages = {1094--1100},
  publisher = {PMLR},
  year = {2020}
}

@inproceedings{li2020towards,
  title={Towards practical multi-object manipulation using relational reinforcement learning},
  author={Li, Richard and Jabri, Allan and Darrell, Trevor and Agrawal, Pulkit},
  booktitle={2020 ieee international conference on robotics and automation (icra)},
  pages={4051--4058},
  year={2020},
  organization={IEEE}
}

@inproceedings{cabi2020sketchy,
  title = {Scaling data-driven robotics with reward sketching and batch reinforcement learning},
  author = {Cabi, Serkan and Colmenarejo, Sergio G{\'o}mez and Novikov, Alexander and Konyushkova, Ksenia and Reed, Scott and Jeong, Rae and Zolna, Konrad and Aytar, Yusuf and Budden, David and Vecerik, Mel and others},
  booktitle = {Proceedings of Robotics: Science and Systems},
  year = {2020}
}

@inproceedings{yi2020clevrer,
  title = {Clevrer: Collision events for video representation and reasoning},
  author = {Yi, Kexin and Gan, Chuang and Li, Yunzhu and Kohli, Pushmeet and Wu, Jiajun and Torralba, Antonio and Tenenbaum, Joshua B},
  booktitle = {International Conference on Learning Representations},
  year = {2020}
}

@inproceedings{bear2021physion,
  title = {Physion: Evaluating physical prediction from vision in humans and machines},
  author = {Bear, Daniel M and Wang, Elias and Mrowca, Damian and Binder, Felix J and Tung, Hsiao-Yu Fish and Pramod, RT and Holdaway, Cameron and Tao, Sirui and Smith, Kevin and Sun, Fan-Yun and others},
  booktitle = {Proceedings of the Neural Information Processing Systems Track on Datasets and Benchmarks},
  volume = {1},
  year = {2021}
}

@article{chi2025diffusionpolicy,
  title={Diffusion policy: Visuomotor policy learning via action diffusion},
  author={Chi, Cheng and Xu, Zhenjia and Feng, Siyuan and Cousineau, Eric and Du, Yilun and Burchfiel, Benjamin and Tedrake, Russ and Song, Shuran},
  journal={The International Journal of Robotics Research},
  volume={44},
  number={10-11},
  pages={1684--1704},
  year={2025},
}

@inproceedings{zhang2024adaptigraph,
  title = {Adaptigraph: Material-adaptive graph-based neural dynamics for robotic manipulation},
  author = {Zhang, Kaifeng and Li, Baoyu and Hauser, Kris and Li, Yunzhu},
  booktitle = {Proceedings of Robotics: Science and Systems},
  year = {2024}
}

@inproceedings{hore2010psnr,
  title={Image quality metrics: PSNR vs. SSIM},
  author={Hore, Alain and Ziou, Djemel},
  booktitle={2010 20th international conference on pattern recognition},
  pages={2366--2369},
  year={2010},
  organization={IEEE}
}

@article{wang2004ssim,
  title = {Image quality assessment: from error visibility to structural similarity},
  author = {Wang, Zhou and Bovik, Alan C and Sheikh, Hamid R and Simoncelli, Eero P},
  journal = {IEEE Transactions on Image Processing},
  volume = {13},
  number = {4},
  pages = {600--612},
  year = {2004}
}

@inproceedings{zhang2018lpips,
  title = {The unreasonable effectiveness of deep features as a perceptual metric},
  author = {Zhang, Richard and Isola, Phillip and Efros, Alexei A and Shechtman, Eli and Wang, Oliver},
  booktitle = {Proceedings of the IEEE Conference on Computer Vision and Pattern Recognition},
  year = {2018}
}

@inproceedings{fan2017pointset,
  title = {A point set generation network for 3d object reconstruction from a single image},
  author = {Fan, Haoqiang and Su, Hao and Guibas, Leonidas J},
  booktitle = {Proceedings of the IEEE Conference on Computer Vision and Pattern Recognition},
  year = {2017}
}

@inproceedings{ponbagavathi2026frame2freq,
  title = {Frame2Freq: Spectral Adapters for Fine-Grained Video Understanding},
  author = {Ponbagavathi, Thinesh Thiyakesan and Seibold, Constantin and Roitberg, Alina},
  booktitle = {Proceedings of the IEEE/CVF Conference on Computer Vision and Pattern Recognition (CVPR)},
  year = {2026}
}

@inproceedings{le2026revisit,
  title={Revisit visual prompt tuning: The expressiveness of prompt experts},
  author={Le, Minh and Nguyen, Anh and Nguyen, Huy and Nguyen, Chau and Tran, Anh T and Ho, Nhat},
  booktitle={International Conference on Learning Representations},
  volume={2026},
  pages={107257--107304},
  year={2026}
}

@inproceedings{lyu2026streamingdepth,
  title={Stabilizing streaming video geometry via dynamic feature normalization},
  author={Lyu, Xiaoyang and Liu, Muxin and Wu, Xiaoshan and Wang, Ruicheng and Huang, Yi-Hua and Sun, Yang-Tian and Shi, Shaoshuai and Qi, Xiaojuan},
  booktitle={Proceedings of the IEEE/CVF Conference on Computer Vision and Pattern Recognition},
  pages={7577--7587},
  year={2026}
}

@inproceedings{hafner2019learning,
  title={Learning latent dynamics for planning from pixels},
  author={Hafner, Danijar and Lillicrap, Timothy and Fischer, Ian and Villegas, Ruben and Ha, David and Lee, Honglak and Davidson, James},
  booktitle={International conference on machine learning},
  pages={2555--2565},
  year={2019},
  organization={PMLR}
}

@article{hafner2025mastering,
  title={Mastering diverse control tasks through world models},
  author={Hafner, Danijar and Pasukonis, Jurgis and Ba, Jimmy and Lillicrap, Timothy},
  journal={Nature},
  volume={640},
  number={8059},
  pages={647--653},
  year={2025}
}

@article{locatello2020slotattention,
  title={Object-centric learning with slot attention},
  author={Locatello, Francesco and Weissenborn, Dirk and Unterthiner, Thomas and Mahendran, Aravindh and Heigold, Georg and Uszkoreit, Jakob and Dosovitskiy, Alexey and Kipf, Thomas},
  journal={Advances in neural information processing systems},
  volume={33},
  pages={11525--11538},
  year={2020}
}

@inproceedings{kipf2022conditional,
  title = {Conditional object-centric learning from video},
  author = {Kipf, Thomas and Elsayed, Gamaleldin Fathy and Mahendran, Aravindh and Stone, Austin and Sabour, Sara and Heigold, Georg and Jonschkowski, Rico and Dosovitskiy, Alexey and Greff, Klaus},
  booktitle = {International Conference on Learning Representations},
  year = {2022}
}

@article{battaglia2016interaction,
  title={Interaction networks for learning about objects, relations and physics},
  author={Battaglia, Peter and Pascanu, Razvan and Lai, Matthew and Jimenez Rezende, Danilo and others},
  journal={Advances in neural information processing systems},
  volume={29},
  year={2016}
}

@inproceedings{kipf2020contrastive,
  title = {Contrastive learning of structured world models},
  author = {Kipf, Thomas and van der Pol, Elise and Welling, Max},
  booktitle = {International Conference on Learning Representations},
  year = {2020}
}

@inproceedings{hu2022lora,
  title = {Lora: Low-rank adaptation of large language models},
  author = {Hu, Edward J and Shen, Yelong and Wallis, Phillip and Allen-Zhu, Zeyuan and Li, Yuanzhi and Wang, Shean and Wang, Lu and Chen, Weizhu},
  booktitle = {International Conference on Learning Representations},
  year = {2022}
}

@inproceedings{kossen2020structured,
  title = {Structured object-aware physics prediction for video modeling and planning},
  author = {Kossen, Jannik and Stelzner, Karl and Hussing, Marcel and Voelcker, Claas and Kersting, Kristian},
  booktitle = {Proceedings of the International Conference on Learning Representations},
  year = {2020}
}

@inproceedings{lin2020improving,
  title={Improving generative imagination in object-centric world models},
  author={Lin, Zhixuan and Wu, Yi-Fu and Peri, Skand and Fu, Bofeng and Jiang, Jindong and Ahn, Sungjin},
  booktitle={International conference on machine learning},
  pages={6140--6149},
  year={2020},
  organization={PMLR}
}

@inproceedings{villar2023ocvp,
  title={Object-centric video prediction via decoupling of object dynamics and interactions},
  author={Villar-Corrales, Angel and Wahdan, Ismail and Behnke, Sven},
  booktitle={2023 IEEE International conference on image processing (ICIP)},
  pages={570--574},
  year={2023},
  organization={IEEE}
}

@inproceedings{rezazadeh2024slotgnn,
  title={SlotGNN: Unsupervised discovery of multi-object representations and visual dynamics},
  author={Rezazadeh, Alireza and Badithela, Athreyi and Desingh, Karthik and Choi, Changhyun},
  booktitle={2024 IEEE International Conference on Robotics and Automation (ICRA)},
  pages={17508--17514},
  year={2024},
  organization={IEEE}
}

@inproceedings{kipf2018neural,
  title={Neural relational inference for interacting systems},
  author={Kipf, Thomas and Fetaya, Ethan and Wang, Kuan-Chieh and Welling, Max and Zemel, Richard},
  booktitle={International conference on machine learning},
  pages={2688--2697},
  year={2018},
  organization={Pmlr}
}

@inproceedings{vansteenkiste2018relational,
  title = {Relational Neural Expectation Maximization: Unsupervised Discovery of Objects and their Interactions},
  author = {van Steenkiste, Sjoerd and Chang, Michael and Greff, Klaus and Schmidhuber, J{\"u}rgen},
  booktitle = {International Conference on Learning Representations},
  year = {2018}
}

@article{zadaianchuk2023objectcentric,
  title={Object-centric learning for real-world videos by predicting temporal feature similarities},
  author={Zadaianchuk, Andrii and Seitzer, Maximilian and Martius, Georg},
  journal={Advances in neural information processing systems},
  volume={36},
  pages={61514--61545},
  year={2023}
}

@article{jiang2024slot,
  title={Slot state space models},
  author={Jiang, Jindong and Deng, Fei and Singh, Gautam and Lee, Minseung and Ahn, Sungjin},
  journal={Advances in Neural Information Processing Systems},
  volume={37},
  pages={11602--11633},
  year={2024}
}

@inproceedings{hoang2026improving,
  title={Improving long-range interactions in graph neural simulators via hamiltonian dynamics},
  author={Hoang, Tai and Trenta, Alessandro and Gravina, Alessio and Freymuth, Niklas and Becker, Philipp and Bacciu, Davide and Neumann, Gerhard},
  booktitle={International Conference on Learning Representations},
  volume={2026},
  pages={55811--55847},
  year={2026}
}

@article{rabiner1989tutorial,
  title={A tutorial on hidden Markov models and selected applications in speech recognition},
  author={Rabiner, Lawrence R},
  journal={Proceedings of the IEEE},
  volume={77},
  number={2},
  pages={257--286},
  year={1989},
}

@inproceedings{yin2019understanding,
  title = {Understanding straight-through estimator in training activation quantized neural nets},
  author = {Yin, Penghang and Lyu, Jiancheng and Zhang, Shuai and Osher, Stanley and Qi, Yingyong and Xin, Jack},
  booktitle = {International Conference on Learning Representations},
  year = {2019}
}

@inproceedings{gilmer2017neural,
  title={Neural message passing for quantum chemistry},
  author={Gilmer, Justin and Schoenholz, Samuel S and Riley, Patrick F and Vinyals, Oriol and Dahl, George E},
  booktitle={International conference on machine learning},
  pages={1263--1272},
  year={2017},
}

@article{sukhbaatar2015end,
  title={End-to-end memory networks},
  author={Sukhbaatar, Sainbayar and Szlam, Arthur and Weston, Jason and Fergus, Rob},
  journal={Advances in neural information processing systems},
  volume={28},
  year={2015}
}

@inproceedings{mhammedi2017efficient,
  title={Efficient orthogonal parametrisation of recurrent neural networks using householder reflections},
  author={Mhammedi, Zakaria and Hellicar, Andrew and Rahman, Ashfaqur and Bailey, James},
  booktitle={International Conference on Machine Learning},
  pages={2401--2409},
  year={2017},
}

@inproceedings{smola2003kernels,
  title={Kernels and regularization on graphs},
  author={Smola, Alexander J and Kondor, Risi},
  booktitle={Learning theory and kernel machines: 16th annual conference on learning theory and 7th kernel workshop, COLT/kernel 2003, Washington, DC, USA, august 24-27, 2003. Proceedings},
  pages={144--158},
  year={2003}
}

@inproceedings{houlsby2019parameter,
  title={Parameter-efficient transfer learning for NLP},
  author={Houlsby, Neil and Giurgiu, Andrei and Jastrzebski, Stanislaw and Morrone, Bruna and De Laroussilhe, Quentin and Gesmundo, Andrea and Attariyan, Mona and Gelly, Sylvain},
  booktitle={International conference on machine learning},
  pages={2790--2799},
  year={2019},
  organization={PMLR}
}

@article{ding2021attention,
  title={Attention over learned object embeddings enables complex visual reasoning},
  author={Ding, David and Hill, Felix and Santoro, Adam and Reynolds, Malcolm and Botvinick, Matt},
  journal={Advances in neural information processing systems},
  volume={34},
  pages={9112--9124},
  year={2021}
}

@article{singh2022simple,
  title={Simple unsupervised object-centric learning for complex and naturalistic videos},
  author={Singh, Gautam and Wu, Yi-Fu and Ahn, Sungjin},
  journal={Advances in neural information processing systems},
  volume={35},
  pages={18181--18196},
  year={2022}
}

@article{oquab2024dinov2,
  title = {DINOv2: Learning Robust Visual Features without Supervision},
  author = {Oquab, Maxime and Darcet, Timoth{\'e}e and Moutakanni, Th{\'e}o and Vo, Huy and Szafraniec, Marc and Khalidov, Vasil and Fernandez, Pierre and Haziza, Daniel and Massa, Francisco and El-Nouby, Alaaeldin and others},
  journal = {Transactions on Machine Learning Research},
  year = {2024}
}

@inproceedings{kingma2015adam,
  title = {Adam: A method for stochastic optimization},
  author = {Kingma, Diederik P. and Ba, Jimmy},
  booktitle = {International Conference on Learning Representations},
  year = {2015}
}

@article{deboer2005tutorial,
  title={A tutorial on the cross-entropy method},
  author={De Boer, Pieter-Tjerk and Kroese, Dirk P and Mannor, Shie and Rubinstein, Reuven Y},
  journal={Annals of operations research},
  volume={134},
  number={1},
  pages={19--67},
  year={2005}
}

@article{ding2026worldgraph,
  title = {WorldGraph: Graph-Native World Modeling},
  author = {Ding, Zezhong and Li, Yipeng and Xie, Xike},
  journal = {arXiv preprint arXiv:2609.34159},
  year = {2026}
}

@inproceedings{jia2022visual,
  title={Visual prompt tuning},
  author={Jia, Menglin and Tang, Luming and Chen, Bor-Chun and Cardie, Claire and Belongie, Serge and Hariharan, Bharath and Lim, Ser-Nam},
  booktitle={European conference on computer vision},
  pages={709--727},
  year={2022}
}
}

\clearpage
\setcounter{page}{1}
\maketitlesupplementary
\section{Additional Method Details}
\label{app:method_details}

This section expands the supporting computations in \cref{sec:methodology}: temporal initialization and history retrieval, state-feature parameterization, update scaling, and prediction supervision. The two core components and their information flow remain specified in the main text.

\subsection{Temporal Initialization and History Readout}
\label[suppsection]{app:history_readout}

\noindent\textbf{Mode Initialization and Shared Projections.} Mode inference starts from the latest up to six observed states. At the earliest state in this window, the relative temporal difference is set to zero and softmax of the four mode scores gives the initial distribution. The remaining observed states follow \cref{eq:temporal_mode_inference}. This distribution is then carried across autoregressive predictions. The three message MLPs in \cref{eq:mode_conditioned_messages} share relative-state and receiver-condition input projections, with mode-specific readouts.

\noindent\textbf{History Readout.} To supply completed interaction changes, this branch uses a content-based readout~\cite{sukhbaatar2015end} over the latest up to six available states in $\mathcal{H}_t$. Separate learned mappings of their slots and conditions yield relative features $\mathbf{r}^{\mathrm{hist}}_{ij,t}$ and conditioning features $\mathbf{c}^{\mathrm{hist}}_{i,t}$. Let $\boldsymbol{\eta}_{ij,\tau}$ denote the projected, normalized relative change $\mathbf{r}^{\mathrm{hist}}_{ij,\tau+1}-\mathbf{r}^{\mathrm{hist}}_{ij,\tau}$. The history message is
\begin{equation}
\begin{aligned}
    \mathbf{b}_{i,t}
      &=\frac{1}{n}\sum_{j\ne i}
        f_{\mathrm{hist}}\!\left(
          \mathbf{r}^{\mathrm{hist}}_{ij,t},\mathbf{c}^{\mathrm{hist}}_{i,t},
          \sum_{\tau}\alpha_{ij,t,\tau}\boldsymbol{\eta}_{ij,\tau}\right),\\
    \mathbf{m}^{\mathrm{hist}}_{i,t}
      &=\mathbf{W}_{\mathrm{hist}}\!\left(
          \mathbf{b}_{i,t}-\frac{1}{N}\sum_{j=1}^{N}\mathbf{b}_{j,t}\right).
\end{aligned}
\label{eq:history_conditioned_messages}
\end{equation}
Here $\tau$ runs from $t-\min(6,|\mathcal{H}_t|)+1$ to $t-1$, where $|\mathcal{H}_t|$ counts available states. An empty sum gives zero retrieved change. Learned linear projections map relative features and source conditions $\mathbf{c}^{\mathrm{hist}}_{j,\tau}$ for matching. The weights $\alpha_{ij,t,\tau}$ are then computed from their mean-squared distances to the projected current features and temporal distance, favoring similar and recent intervals. The shared MLP $f_{\mathrm{hist}}$ combines the retrieved changes with current relative features and receiver conditions $\mathbf{c}^{\mathrm{hist}}_{i,t}$ to form messages for object $i$. Their source-wise average is $\mathbf{b}_{i,t}$. Subtracting its across-object mean removes the shared message component, and $\mathbf{W}_{\mathrm{hist}}$ projects the result to the dynamics input space.

\subsection{State Features and Coordinate Parameterization}
\label[suppsection]{app:refinement_parameterization}

\noindent\textbf{State Features.} A shared encoder constructs the context used by the edge-weight and change-transformation readouts:
\begin{equation}
    \mathbf{z}_{i,t}
      =f_{\mathrm{enc}}\!\left(
          \mathbf{s}_{i,t},\Delta\mathbf{s}_{i,t},\mathcal{C}_t\right).
\label{eq:refinement_features}
\end{equation}
Here $f_{\mathrm{enc}}$ uses a shared linear layer followed by SiLU to encode the current slot, completed increment, and available host conditions. The fixed feature-wise standard deviations $\boldsymbol{\sigma}$ are precomputed from encoded slot sequences, and $\boldsymbol{\mu}$ is the corresponding fixed feature-wise mean. State features use $(\mathbf{s}-\boldsymbol{\mu})\oslash\boldsymbol{\sigma}$, while increments are divided by $\boldsymbol{\sigma}$ to balance their numerical scales.

\noindent\textbf{Coordinate Transformation.} A shared linear head $f_{\mathrm{dir}}$ maps $\mathbf{z}_{i,t}$ to two $d$-dimensional reflection-parameter vectors. Their Householder reflections compose to give $\mathbf{O}_{i,t}$, which preserves vector lengths. Its transpose maps transported corrections back to the original slot coordinates.

\noindent\textbf{Transport Scaling.} Each feature dimension has a trainable scalar initialized to zero. Applying $\tanh$ yields the corresponding entry of $\boldsymbol{\gamma}\in(-1,1)^d$ in \cref{eq:transport_residual}. These weights are shared across objects and time steps.

\subsection{Context-Adaptive Update Scaling}
\label[suppsection]{app:update_scaling}

To determine the update magnitude in each feature dimension, a shared scaling network $f_{\mathrm{scale}}$ predicts feature-wise adjustments from the current state $\mathbf{s}_{i,t}$, conditioned prediction $\mathbf{P}_{t+1}$, and relation residual $\mathbf{d}_{i,t}$, together with recent motion from $\mathcal{H}_t$, host conditions $\mathcal{C}_t$, and pairwise messages weighted by $\mathbf{W}_t$. These adjustments determine the feature-wise scale $\boldsymbol{\lambda}_{i,t}$:
\begin{equation}
\begin{aligned}
    \boldsymbol{\lambda}_{i,t}
      &=\operatorname{clip}_{[0,2]}\!\Bigl(\mathbf{1}
          +f_{\mathrm{scale}}\!\bigl(
          \mathbf{s}_{i,t},\mathbf{P}_{t+1},\\
      &\qquad\mathbf{d}_{i,t},\mathcal{H}_t,\mathcal{C}_t,
          \mathbf{W}_t\bigr)\Bigr).
\end{aligned}
\label{eq:feature_update_scale}
\end{equation}
The unit offset gives unit scaling for the zero-initialized output. The range $[0,2]$ permits attenuation and bounded amplification. \Cref{eq:combined_graph_correction} applies these scales to the complete increment $(\mathbf{s}^{P}_{i,t+1}-\mathbf{s}_{i,t})+\mathbf{d}_{i,t}$. Thus, unit scaling retains the full proposed update, values below one attenuate it, and values above one amplify it within the prescribed range.

\subsection{Prediction Supervision}
\label[suppsection]{app:prediction_supervision}

The frozen encoder supplies future target slots $\mathbf{S}_{T+1:T+H}$ for the autoregressive predictions $\widehat{\mathbf{S}}_{T+1:T+H}$. The normalized slot error averages over future steps, slots, and feature dimensions:
\begin{equation}
    \ell_{\mathrm{slot}}
      =\frac{1}{HNd}\sum_{h=1}^{H}\sum_{i=1}^{N}
        \left\|(\widehat{\mathbf{s}}_{i,T+h}
                  -\mathbf{s}_{i,T+h})
                  \oslash\boldsymbol{\sigma}\right\|_2^2.
\label{eq:slot_prediction_loss}
\end{equation}
Here $h$ indexes the future step and $\boldsymbol{\sigma}$ is the fixed feature-wise scale used during refinement. Reconstruction loss $\ell_{\mathrm{rec}}$ compares decoded predictions with their corresponding future images. \Cref{eq:plugin_objective} combines the two losses. Gradients propagate through the frozen host to the mode messages, relation weights, coordinate transformations, and residual readouts, while only plug-in parameters are updated.

\section{Additional Datasets and Baselines Information}
\label{app:datasets_baselines}

This section describes the datasets and host models used in our three evaluation tasks. We first introduce the scene content and prediction targets of each dataset, then summarize the representation and dynamics modeling of each baseline.

\subsection{Dataset Information}
\label{app:datasets}

\Cref{tab:appendix_dataset_overview} summarizes the nine datasets and their task targets.

\begin{table*}[t]
    \centering
    \caption{Datasets and task targets across the three evaluation tasks.}
    \label{tab:appendix_dataset_overview}
    \small
    \setlength{\tabcolsep}{4pt}
    \renewcommand{\arraystretch}{1.2}
    \begin{tabularx}{\textwidth}{@{}p{0.24\textwidth}p{0.24\textwidth}X@{}}
        \toprule
        \textbf{Task} & \textbf{Dataset} & \textbf{Target} \\
        \midrule
        \multirow[c]{4}{0.24\textwidth}{Video prediction} & ButtonPress & Robot motion during button interaction \\
        & Sketchy & Future frames of real robot manipulation \\
        & BlockPush & Robot and block motion during pushing \\
        & Grid & Motion of two independently moving shapes \\
        \midrule
        \multirow[c]{2}{0.24\textwidth}{Physical scene understanding} & CLEVRER & Answers about objects and physical events \\
        & Physion & Future contact between designated objects \\
        \midrule
        \multirow[c]{3}{0.24\textwidth}{Goal-conditioned planning} & PushT & Actions that move a block to a target pose \\
        & Rope & Actions that reshape a rope toward a goal \\
        & Granular & Actions that rearrange particles toward a goal \\
        \bottomrule
    \end{tabularx}
\end{table*}

\subsubsection{Video Prediction}

The four datasets cover simulated manipulation, real robot interactions, and stochastic multi-object motion.

\noindent\textbf{ButtonPress.} Based on the Meta-World environment~\cite{yu2020metaworld}, ButtonPress depicts a Sawyer robot arm approaching and pressing a button. The articulated robot and textured scene make its visual dynamics different from simple rigid-object translation.

\noindent\textbf{Sketchy.} Sketchy~\cite{cabi2020sketchy} contains real robot experience involving object manipulation. Our video subset contains lifting and stacking demonstrations from two front-facing cameras. These videos include real-image appearance variation and partial occlusion during manipulation.

\noindent\textbf{BlockPush.} This simulated tabletop environment, inspired by relational manipulation~\cite{li2020towards} and used in PlaySlot~\cite{villar2025playslot}, contains a robot arm and multiple colored blocks. The manipulation task involves pushing a distinguished block toward a marked target. Its videos contain robot motion, object contact, and changes in the positions of multiple blocks.

\noindent\textbf{Grid.} Introduced by PlaySlot~\cite{villar2025playslot}, Grid contains colored geometric shapes moving on a two-dimensional background. Its two-object variant contains shapes that move along the grid directions or remain still, reverse direction at image boundaries, and change their motion stochastically.

\subsubsection{Physical Scene Understanding}

These datasets assess whether visual dynamics support reasoning about events and future outcomes.

\noindent\textbf{CLEVRER.} CLEVRER~\cite{yi2020clevrer} contains synthetic videos of objects with varying shapes, colors, and materials undergoing physical interactions. Its four question categories concern observed attributes and events (descriptive), explanations of events (explanatory), future events (predictive), and outcomes under hypothetical changes (counterfactual).

\noindent\textbf{Physion.} Physion~\cite{bear2021physion} contains eight scenario families: Collide, Contain, Dominoes, Drape, Drop, Link, Roll, and Support. Each example asks whether a designated pair of objects will make contact as the scene develops. The videos include varied object geometry, appearance, and rigid or deformable interactions.

\subsubsection{Goal-Conditioned Planning}

These environments cover goal-directed manipulation of rigid objects, deformable bodies, and collections of particles.

\noindent\textbf{PushT.} PushT~\cite{chi2025diffusionpolicy} is a planar manipulation environment in which a circular pusher moves a T-shaped block to a target position and orientation. Contact location affects both translation and rotation, producing action-dependent rigid-body motion.

\noindent\textbf{Rope.} The Rope environment~\cite{zhang2024adaptigraph} involves pushing a deformable rope toward a target configuration. An action can change the local shape and propagate deformation along the rope, producing spatially coupled non-rigid motion.

\noindent\textbf{Granular.} Granular~\cite{zhang2024adaptigraph} involves rearranging a collection of particles through pushing. Compared with Rope, the particles can separate and undergo many local collisions, producing collective changes in the material's shape. The manipulation objective is to bring this particle distribution toward a target configuration.

\subsection{Baseline Information}
\label{app:baselines}

Our six hosts cover object-centric, factorized, and patch-based visual dynamics. Their native representations and conditioning mechanisms determine the prediction interface available to the plug-in.

\subsubsection{Host Models}

\noindent\textbf{PlaySlot.} PlaySlot~\cite{villar2025playslot} first obtains temporally aligned slots with a pretrained object-centric encoder. Its inverse dynamics model infers latent actions from video transitions, and its conditional dynamics predictor uses these actions and slot history to generate future object states. A decoder renders the predicted slots into video frames.

\noindent\textbf{SlotFormer.} SlotFormer~\cite{wu2023slotformer} projects object slots into a Transformer that jointly models their temporal evolution and interactions. It predicts future slots autoregressively from observed slot history, with shared temporal positional encodings across objects. Its predicted representations support video generation and downstream physical scene understanding.

\noindent\textbf{FLAM.} FLAM~\cite{wang2026factored} learns a visual tokenizer and decomposes its features into factors. A shared inverse dynamics model infers a latent action for each factor, and a shared forward dynamics model predicts the factors' next values. An aggregator combines these predictions with visual features before decoding the next frame.

\noindent\textbf{C-JEPA.} C-JEPA~\cite{nam2026causaljepa} trains a predictor on frozen object-centric representations using object-level latent masking. Its objective combines completion of masked history with future-state prediction, encouraging use of information from other objects. At prediction time, observed object history and available action or proprioceptive inputs condition future latent states. The predicted representations support downstream reasoning and goal-conditioned planning.

\noindent\textbf{DINO-WM.} DINO-WM~\cite{zhou2025dinowm} uses spatial patch features from a frozen DINOv2~\cite{oquab2024dinov2} encoder and learns action-conditioned dynamics in that feature space. Planning optimizes candidate actions to bring predicted features toward the encoded visual goal.

\noindent\textbf{DDP-WM.} DDP-WM~\cite{yin2026ddpwm} separates primary dynamics from background updates. It combines historical feature fusion, dynamic localization, sparse prediction of selected regions, and a low-rank correction for the remaining visual context. The resulting action-conditioned predictions are used for model-predictive control. This host tests the plug-in alongside an explicitly efficiency-oriented patch-dynamics architecture.

\subsubsection{Plug-in Baselines}

\noindent\textbf{C-SWM.} C-SWM~\cite{kipf2020contrastive} learns object-factored graph transitions using a contrastive objective. We use the frozen host encoder to supply object representations, retain the object MLP, transition GNN, and contrastive training, and map the learned transitions back to host states through a residual readout.

\noindent\textbf{IGNS.} IGNS~\cite{hoang2026improving} combines message-passing warmup, port-Hamiltonian latent dynamics, and multi-step supervision to model long-range interactions in physical simulation. We adapt its graph-dynamics module to host-derived object representations for future-state prediction.

\noindent\textbf{LoRA.} LoRA~\cite{hu2022lora} adds trainable low-rank updates to existing linear projections while keeping their pretrained weights fixed. It provides a parameter-efficient baseline for adapting the predictor without introducing explicit object relations.

\noindent\textbf{Frame2Freq.} Frame2Freq~\cite{ponbagavathi2026frame2freq} combines time-domain processing with temporal Fourier transforms over multiple window scales. Learned spectral filters capture changes at different temporal scales. We apply this temporal--spectral adapter to available host-feature histories for prediction.

\noindent\textbf{VAPT.} VAPT~\cite{le2026revisit} extends visual prompt tuning with adaptive prompt experts to increase the expressiveness of prompt-based adaptation. We insert its visual prompts into the host's Transformer to condition prediction while keeping the original Transformer weights fixed.

\noindent\textbf{DyFN.} DyFN~\cite{lyu2026streamingdepth} uses recurrent temporal context to predict normalization statistics and modulate visual features, originally stabilizing pretrained monocular geometry models on video streams. We adapt this recurrent feature-modulation mechanism to the host's visual representations for dynamics prediction.

\subsection{Rationale for Dataset and Baseline Selection}
\label{app:benchmark_rationale}

The datasets examine future-image prediction, physical reasoning, and goal-conditioned manipulation. The video datasets vary in appearance and motion structure, CLEVRER and Physion assess events and physical outcomes, and PushT, Rope, and Granular cover rigid, deformable, and particulate manipulation. The hosts span object-centric, factorized, and patch-based representations with different conditioning mechanisms, testing adaptation across established prediction interfaces. Within these interfaces, the plug-in baselines compare different ways of enhancing the frozen predictor: C-SWM tests contrastively learned object-graph transitions, IGNS tests an alternative latent graph-dynamics design, and LoRA provides a standard parameter-efficient low-rank reference. Frame2Freq examines temporal--spectral adaptation of motion history, VAPT tests prompt-based conditioning, and DyFN tests recurrent feature modulation. Together, these choices assess RelWorld across varied downstream uses and compare its relational design with both alternative graph mechanisms and general adaptation strategies.

\section{Experimental Details}
\label{app:experimental_details}

\subsection{Video Prediction}
\label{app:video_prediction_protocol}

\noindent\textbf{Prediction Setting.} Following PlaySlot~\cite{villar2025playslot}, videos are evaluated at $64\times64$ resolution with six context frames and fifteen predicted frames. Host-training windows contain eight future targets. PlaySlot and FLAM infer latent-action conditions from reference transitions through their native inverse dynamics models, while SlotFormer conditions on observed slot history. Paired comparisons use identical evaluation clips and conditions.

\noindent\textbf{ButtonPress.} Following PlaySlot's random-to-expert setting~\cite{villar2025playslot}, random-exploration videos supply training and validation windows, and 100 expert sequences form the evaluation set.

\noindent\textbf{Sketchy.} We use full-view crops from the two front cameras of the public lifting and stacking demonstrations~\cite{cabi2020sketchy}. The 395 source episodes are split into 316 training and 79 held-out episodes before separating views, yielding 632 training videos and 158 evaluation clips. Training uses multiple temporal windows. Evaluation uses the fixed initial 21 frames.

\noindent\textbf{BlockPush.} Following PlaySlot~\cite{villar2025playslot}, we use 20,000 random-exploration videos for training, 2,000 for validation, and 500 expert sequences for evaluation. Plug-in post-training uses the random-exploration training partition.

\noindent\textbf{Grid.} The released PlaySlot generator~\cite{villar2025playslot} supplies the motion sequences. Validation and evaluation each use a fixed, separately generated set of 500 sequences.

\noindent\textbf{Host Training and Post-Training.} PlaySlot~\cite{villar2025playslot} uses released weights. SlotFormer~\cite{wu2023slotformer} trains dynamics on frozen object representations. FLAM~\cite{wang2026factored} trains its tokenizer before dynamics. Each host remains frozen during plug-in post-training and supplies its native representations and conditions.

\subsection{Physical Scene Understanding}
\label{app:physical_understanding_protocol}

\noindent\textbf{CLEVRER.} Following SlotFormer~\cite{wu2023slotformer} and C-JEPA~\cite{nam2026causaljepa}, trajectories contain 128 observed and 32 predicted frames. We retain the released frame sampler, using the extended trajectory for predictive questions and observed frames for the remaining categories. ALOE~\cite{ding2021attention} predicts answers from the sampled slot features and question tokens. It is trained for 400 epochs using Adam~\cite{kingma2015adam} with learning rate $10^{-3}$, cosine decay, and 10\% warmup. We evaluate the epoch-400 checkpoint on all 76,368 questions from the 5,000 public validation videos. Overall accuracy is computed over individual questions, with a multiple-choice question counted as correct only when all its options are correct.

\noindent\textbf{Physion.} We follow SlotFormer's observation-plus-rollout protocol~\cite{wu2023slotformer}, with separate dynamics-training, readout-fitting, and testing partitions. Frozen STEVE~\cite{singh2022simple} encodes $128\times128$ frames into six 192-dimensional slots. Dynamics training uses fifteen context states and ten future targets sampled every three frames. Readout trajectories combine 45 observed frames with 30 interleaved forecast frames. C-JEPA uses the same representations and temporal interface.

The contact readout is trained for 50 epochs using Adam with learning rate $10^{-3}$ and cosine decay. Readout-validation accuracy selects its checkpoint at a fixed threshold of 0.5. Testing covers all eight scenarios. Paired conditions share the readout architecture, partitions, and fitting budget.

\subsection{Goal-Conditioned Planning}
\label{app:planning_protocol}

\noindent\textbf{PushT.} We follow C-JEPA's MPC protocol~\cite{nam2026causaljepa}. Three evaluation seeds each specify 50 initial-state--goal pairs, totaling 150 episodes. Goals occur 25 environment steps after the initial state. The planner predicts five steps with five actions per step and executes the resulting 25 actions before replanning, within a 50-step episode budget. The cross-entropy method (CEM)~\cite{deboer2005tutorial} uses 300 candidates, 30 optimization iterations, and 30 elites. Success requires position error below 20 and orientation error below $20^\circ$.

\noindent\textbf{Rope and Granular.} We use DDP-WM's released planning configurations~\cite{yin2026ddpwm}. Each environment has ten evaluation cases, with goals five dataset steps after the initial state. MPC plans and executes five actions per iteration for three iterations. Following the released evaluation instructions, we average Chamfer distance over the ten cases within each iteration and report the lowest of the three means. CEM uses 300 candidates and 30 elites, with ten optimization iterations on Rope and thirty on Granular. DINO-WM uses its dense feature cost. DDP-WM retains its released task-specific cost, including the Granular sparse mask.

\subsection{Details of Hardware Information}
\label{app:hardware_information}

The server is equipped with two AMD EPYC 9654 96-core CPUs (384 logical CPU cores), approximately 500\,GiB of system RAM, and eight NVIDIA GeForce RTX 5090 GPUs with 32\,GB of memory each.

\section{Additional Ablation Studies}
\label{app:additional_ablations}

We complement the component ablation in \cref{sec:ablation_study} by examining the mode-transition prior and the individual refinement operations on SlotFormer / Physion and PlaySlot / ButtonPress.

\subsection{Ablation Settings}

\noindent\textbf{w/o Markov prior.} We remove the learned transition prior and compute mode probabilities from the current evidence scores alone. Recent relative changes remain available to the selector, isolating the contribution of propagating mode probabilities across steps.

\noindent\textbf{w/o Antisymmetric Transport.} We set $\mathbf{A}_t=\mathbf{0}$ in the transport system, retaining the continuous edge weights, symmetric Laplacian, and coordinate alignment. This tests directed mixing beyond symmetric smoothing.

\noindent\textbf{w/o Householder Alignment.} We replace both the object-dependent alignment and its transpose readback with identity mappings. Feature normalization and graph transport are retained, so changes are compared directly in their original feature coordinates.

\noindent\textbf{w/o Explicit Change Transport.} We set $\mathbf{r}^{\mathrm{tr}}_{i,t}=\mathbf{0}$ while preserving the pairwise predicted-state messages and residual readout. Continuous relation weights remain available to update scaling, isolating the contribution of transporting predicted changes.

\noindent\textbf{MLP Residual Readout.} We replace both pairwise-state aggregation and the transport residual with a shared object-wise MLP using the normalized predicted slot, latest completed increment, and host conditions. Its parameter count approximately matches the replaced blocks. Input-side conditioning and context-adaptive update scaling are retained, including relational context in the scaling network.

\begin{table}[ht]
    \centering
    \captionsetup{skip=5pt}
    \caption{Fine-grained ablations on SlotFormer / Physion and PlaySlot / ButtonPress. Higher is better.}
    \label{tab:additional_ablations}
    \small
    \setlength{\tabcolsep}{4pt}
    \renewcommand{\arraystretch}{1.15}
    \begin{tabularx}{\columnwidth}{@{}Xcc@{}}
        \toprule
        \textbf{Setting} & \shortstack{\textbf{Physion}\\Acc. (\%) $\uparrow$}
        & \shortstack{\textbf{ButtonPress}\\PSNR $\uparrow$} \\
        \midrule
        \rowcolor{pluginrow}
        \textbf{RelWorld} & \textbf{66.30} & \textbf{31.24} \\
        w/o Markov prior & 65.96 & 31.07 \\
        w/o Antisymmetric Transport & 65.67 & 30.65 \\
        w/o Householder Alignment & 64.96 & 30.21 \\
        w/o Explicit Change Transport & 64.34 & 30.02 \\
        MLP Residual Readout & 64.22 & 30.11 \\
        \bottomrule
    \end{tabularx}
\end{table}

\subsection{Results and Analysis}

RelWorld performs best on both tasks in \cref{tab:additional_ablations}. Removing the Markov prior lowers both scores despite retaining recent-motion features, supporting the use of previous mode probabilities alongside current evidence. Removing antisymmetric transport also reduces both scores while preserving symmetric smoothing, indicating that unequal directional influence provides useful information beyond smoothing alone.

The larger drops concern how predicted changes are represented and propagated. Without alignment, ButtonPress PSNR falls by $1.03$\,dB, suggesting that direct comparison in the original feature coordinates limits refinement. Removing explicit change transport reduces Physion accuracy by an absolute $1.96\%$ and ButtonPress PSNR by $1.22$\,dB despite retaining predicted-state messages. Thus, predicted changes supply complementary information to neighboring predicted states. The approximately parameter-matched MLP also incurs an absolute $2.08\%$ accuracy drop on Physion and a $1.13$\,dB PSNR drop on ButtonPress, showing that independent object-wise corrections do not recover the benefits of cross-object refinement. Overall, these results support propagating mode probabilities across steps and relation-weighted refinement, with alignment and explicit change transport accounting for the larger drops.

\end{document}